\documentclass[11pt]{article}

\usepackage[utf8]{inputenc}
\usepackage[T1]{fontenc}
\usepackage{lmodern}
\usepackage[a4paper,margin=1in]{geometry}
\usepackage{microtype}
\usepackage{amsmath,amssymb}
\usepackage{graphicx}
\usepackage{booktabs}
\usepackage{multirow}
\usepackage{array}
\usepackage{xcolor}
\usepackage{listings}

\usepackage{enumitem}
\usepackage[round,authoryear]{natbib}
\usepackage[colorlinks=true,
            citecolor={blue!50!black},
            linkcolor={blue!50!black},
            urlcolor={blue!50!black}]{hyperref}
\usepackage{url}
\usepackage{caption}
\usepackage{float} 
\usepackage{placeins} 
\usepackage{pdflscape}
\lstdefinestyle{icqtpy}{
basicstyle=\ttfamily\scriptsize,
keywordstyle=\color{blue!55!black},
commentstyle=\color{green!40!black}\itshape,
stringstyle=\color{red!55!black},
numbers=none, breaklines=true, breakatwhitespace=false,
showstringspaces=false, columns=fullflexible, frame=single,
framerule=0.3pt, rulecolor=\color{black!30},
aboveskip=0.75\baselineskip,
belowskip=0.75\baselineskip,
xleftmargin=0.5em, language=Python}
\lstdefinestyle{icqttext}{
basicstyle=\ttfamily\scriptsize, numbers=none, breaklines=true,
showstringspaces=false, columns=fullflexible, frame=single,
framerule=0.3pt, rulecolor=\color{black!30},
aboveskip=0.75\baselineskip,
belowskip=0.75\baselineskip,
xleftmargin=0.5em
}

\graphicspath{{figures/}}

\usepackage{titlesec}
\titlespacing*{\section}{0pt}{2ex plus 0.5ex minus 0.3ex}{0.8ex plus 0.3ex}
\titlespacing*{\subsection}{0pt}{1.8ex plus 0.6ex minus 0.2ex}{0.6ex plus 0.2ex}
\titlespacing*{\subsection}{0pt}{1.6ex plus 0.5ex minus 0.2ex}{0.6ex plus 0.2ex}
\newcommand{\fastrlm}{\texttt{fast-rlm}}
\newcommand{\code}[1]{\texttt{#1}}

\title{\textbf{In-Context Skill Libraries (ICSL): A Framework Study for Training-Free Skill Learning from Raw Experiences}}

\author{
  Avishek Biswas \quad Lukas Judith \quad Suraj Narayanan Sasikumar \\
  \textit{Socialtrait AI} \\
  \texttt{\{avishek, lukas, suraj\}@socialtrait.ai}
}

\date{}

\begin{document}
\maketitle

\begin{center}
\small
Code: \url{https://github.com/socialtrait/icsl-skill-distill}
\end{center}

\begin{abstract}
\noindent
A well-written agent skill is a self-contained instruction indicating what the
ideal action(s) should be given a particular environment state. We propose \textbf{ICSL}
(\textit{In-Context Skill Libraries}), a framework for extracting skill libraries from
raw agent rollouts without updating any model weights. Each skill is written in
prose for the actor to consult in its prompt: it names a situation, gives an action for it, and
carries a lesson about how useful that action is. ICSL constructs these skills from the agent's own
successful and failed attempts, reducing the considerable human effort of
writing and revising them by hand. We study two skill extractors, namely \textbf{HT-ICSL} (\textit{Hierarchical
Trajectory ICSL}) and \textbf{RLM-ICSL} (\textit{Recursive Language Model ICSL}). HT-ICSL annotates steps, distills skills from each episode, and aggregates them
into a list, whereas RLM-ICSL places the raw rollouts in
a Python REPL and lets the model choose what to inspect and how to manage its
context before producing candidate skills. Both HT-ICSL and RLM-ICSL produce
libraries that outperform the no-skills baselines on TextCraft and ALFWorld;
the best skills placed directly in the actor's prompt improve task success
by $0.104$ on TextCraft and $0.260$ on ALFWorld. On HotPotQA, the best library
scores $0.825$ answer F1, compared with $0.828$ without skills. We compare both extractors against two concurrent
training-free methods: across the three environments, under both full-library
prompting and catalog-based lookup, the stronger ICSL variant leads in five of
the six comparisons and ties in the sixth.
\end{abstract}

\section{Introduction}
\label{sec:intro}

In one of our ALFWorld rollouts, an agent looking for an egg opened the
microwave, found it empty, and went back to the microwave again later in the
same episode; the egg was on a countertop, and the search only progressed once
the agent looked elsewhere. Our system distilled a reusable lesson from this
episode: once a container has been checked and found empty, search other
surfaces instead of revisiting it. The lesson is not tied to microwaves or to
eggs, and nothing in it depends on the room the episode took place in. This is
what an agent skill is \citep{anthropic2025skills}: a piece of text recording a
procedure or a lesson, together with a short header saying what it is for, so an
agent can read the header, judge that the skill applies, and pull in the details
only when it needs them.

Someone has to write those files. Doing it by hand means reading through
episodes, working out which part of the environment the agent misunderstood, and
phrasing a correction general enough to apply beyond the episode it came from.
The result then has to be maintained: a skill written against one version of an
environment can become wrong when the environment changes, and a library
assembled over time accumulates skills that overlap or contradict each other.
All of this recurs for every new environment an agent is deployed in.

The episodes themselves contain the same information. A rollout that succeeded
holds the procedure that worked; a rollout that failed holds the
misunderstanding a skill should correct. If a language model reads the rollouts and writes the file, the library
comes from experience rather than from an author. Methods that do this sit on
one side of a broader choice about where knowledge from experience is kept.
Fine-tuning puts it in the model's parameters, where it is tied to that actor
and not separately inspectable. Training-free methods leave it in text that an
off-the-shelf actor reads at inference time
\citep{anthropic2025skills,yang2026skillopt,youtuagent2025tfgrpo}. The
resulting artifact can be read, edited, and supplied to different actors without
updating their parameters. Our work sits with the
training-free, skill-shaped methods, and we compare directly against two of
them.

Training-Free GRPO \citep{youtuagent2025tfgrpo} samples several rollouts of the
same query and has a language model compare them against one another, writing
the difference between a better and a worse attempt into a growing set of
insights that is appended to the actor's prompt. SkillOpt \citep{yang2026skillopt}
treats the library as a document under optimization: an optimizer model proposes
bounded edits to a single skill file, and an edit is kept only if it improves a
held-out validation score. Both are training-free, and both build their library
by reading rollouts, which makes them the appropriate comparison for us.

Extracting a skill from a rollout is only one of the decisions such a pipeline
makes. A skill also has to say enough to be useful on a task that is not the one
it came from. When selecting from a catalog, an agent must judge
relevance from the information shown before fetching the skill body. A library that grows with every rollout needs some way of
merging skills that say the same thing. The finished library then has to
be laid out in a prompt. Each of the methods above settles all of these at once,
as part of one recipe, so a difference in score between two of them does not say
which decision produced it.

In ICSL, both extractors return skills in the same format and use the same
library maintenance procedure. We can therefore compare extraction approaches
while holding the later steps fixed, or hold a library fixed and vary its
frontmatter or inference harness.

Within the framework we build two extractors that differ in how much structure
we impose on extraction. Both receive a list of episodes and return candidate
skills. In HT-ICSL, we use a fixed sequence of prompts to annotate steps and
distill skills from each episode, then aggregate the skills into one list.
In RLM-ICSL, we supply the output schema, instructions, and analysis tools,
and let the model choose its inspection procedure. We place the episodes in a
Python REPL available to a recursive language model
\citep{zhang2025rlm,fastrlm}, which greps, slices and compares episodes and
chooses which fragments to read into its context before producing skills.
We pass either extractor's output to the shared compactor to merge overlapping
skills and add new skills to the existing library.

We evaluate both on HotPotQA
\citep{yang2018hotpotqa}, TextCraft \citep{prasad2023adapt} and ALFWorld
\citep{shridhar2021alfworld}, distilling three independent libraries per
extractor and environment and scoring them on held-out seeds with a
\code{gemini-2.5-flash} actor. Both improve performance on TextCraft and
ALFWorld; on HotPotQA, the best library scores similarly to the no-skills actor.
Against Training-Free GRPO and SkillOpt, the best ICSL variant
leads in five of the six environment--harness comparisons and ties Training-Free
GRPO in the sixth. In these comparisons RLM-ICSL scores higher under ReAct and
HT-ICSL under all-in-system, and the two libraries also differ in how much of
each environment's task space they cover. We also report what distillation costs in tokens, and ablate the
frontmatter variants and the amount of skill content the actor receives.

\section{The framework}
\label{sec:framework}

ICSL builds a skill library by letting an agent collect experiences inside an environment, reading
the trajectories, and distilling reusable skills from the observed rewards. Initially, we start with an empty skill library, and let the agent play without any learned
skills in its context. Each episode contains a trajectory of observation-action pairs recorded from the agent's initial state till the terminal state. After the first set of episodes finish, the trajectories are processed by an \textbf{extractor}, which proposes a list of skills that \textit{could} help the agent perform more optimally in future episodes, and these first set of skills become our initial skill library. In this paper, we explore two extractors: \textbf{HT-ICSL}, which annotates steps within each episode, distills episode-level skills, and aggregates them into a list, and \textbf{RLM-ICSL}, which lets a recursive language model inspect the raw rollouts in a Python REPL and choose what to extract. Both produce skills in a shared five-field format: title, content, use/avoid conditions, applicable state, and confidence. The body is inspired by a Q-table entry: it describes what to do in a particular situation and what makes that action useful, expressing the lesson in prose. The experience collection loop then continues as the agent generates new rollouts inside the environment, but this time we inject the learned skills into its context by routing through an intelligent \textbf{picker} (Figure~\ref{fig:pipeline}).

In the runs that build our libraries, skills are selected through a randomly
sampled candidate pool. Before each episode begins, a small subset of skills is
drawn from the current skill library and handed to the picker. The picker is one
of several ways the framework can expose skills during construction; the whole
library can also be placed directly in the prompt. The picker reads a catalog
entry derived from each offered skill, judges from the opening observation which
of them look relevant, and loads the ones it chooses. The bodies of those skills
then stay in the actor's context for the rest of the episode.

Offering the picker a random subset of skills lets us collect statistics that
give a rough estimate of each skill's \textit{value}. As episodes are recorded,
we keep a record for each skill of (1) how often it was offered to the picker,
(2) how often the picker chose it, and (3) the rewards of the episodes that used
it. The record is coarse: a reward is earned by an entire episode, and it is
credited to every skill the picker loaded for that episode. Over enough episodes,
however, it is enough to tell skills that are regularly chosen from those that
are regularly ignored, and to see which of the chosen skills tend to appear in
episodes that go well.

As new episodes are recorded, the \textbf{extractor} distills new candidate
skills from the experience collected so far, and the \textbf{compactor} merges these into the existing
library. The compactor keeps the library \textit{lean}: a candidate that overlaps
with an existing skill is merged into it, and one that does not is added as a new
entry. Once every iteration has finished, an optional \textbf{pruning} pass uses
the records above to remove two kinds of skill: those offered many times but
rarely chosen, and those chosen often whose episodes earned little reward. Each
criterion applies only after the skill has been offered, or chosen, a minimum
number of times (\S\ref{sec:dedup}).

We finish construction by saving the skill library. Section~\ref{sec:inference}
describes how we use that frozen library on new episodes.

\begin{figure}[t]
\centering
\[
\begin{gathered}
\text{Current library}
  \xrightarrow{\text{picker}} \text{Rollouts}
  \xrightarrow{\text{extractor}} \text{Candidate skills}\\[1ex]
\text{Current library} + \text{Candidate skills}
  \xrightarrow{\text{compactor}} \text{Updated library}
\end{gathered}
\]
\caption{The skill library construction loop. The updated library supplies
skills for the next group of rollouts. We record offers, picks, and episode
rewards for pruning, and save the completed library when construction ends.
The first group of rollouts starts with an empty library.}
\label{fig:pipeline}
\end{figure}

Table~\ref{tab:components} summarizes the experiences, skills, and components
used to construct the library.

\begin{table}[htbp]
\centering
\small
\renewcommand{\arraystretch}{1.2}
\begin{tabular}{@{}p{0.25\linewidth}p{0.71\linewidth}@{}}
\toprule
\textbf{Element} & \textbf{Role} \\
\midrule
Experiences & A list of recorded episodes. Each episode is an ordered list of steps, where the actor reads an observation, takes an action, and receives a reward and the next observation. \\
Skill & A reusable instruction that describes when it applies, what to do, and the lesson learned from experience. \\
Extractor (\S\ref{sec:extractor}) & Turns recorded experience into candidate skills. We implement HT-ICSL and RLM-ICSL. \\
Skill Library & The collection of skills accumulated across episodes. It is updated during construction and frozen for use at inference time. \\
Compactor (\S\ref{sec:dedup}) & Merges overlapping skills to reduce redundancy in the library. \\
Picker & During library construction, selects relevant skills from a randomly sampled candidate pool. The selected skills stay in the actor's context for the episode. \\
Pruning & Removes rarely selected or low-performing skills using recorded offers, picks, and episode outcomes, once the required minimum counts are met. \\
\bottomrule
\end{tabular}
\caption{The experiences, skills, and components used in library construction.}
\label{tab:components}
\end{table}

\subsection{Design inspiration: Q-learning and in-context learning}
\label{sec:qtable}

In tabular Q-learning, an agent uses its collected experience to estimate how
useful an action is in a given state and records that estimate as a numerical
Q-value in a table
\citep{watkins1992qlearning,suttonbarto2018rl}. ICSL takes inspiration from this
design and applies it in natural language. Each skill we generate names a
situation (or state), describes an action, and records a lesson about its
usefulness in the skill library. This lesson plays the role of a textual
Q-value, with a confidence indicating how strongly the extractor endorses it.
Together, these skills form a skill library that the actor can consult
when it encounters a similar situation.

As described in \S\ref{sec:framework}, our experience-to-skill distillation
algorithm follows an iterative cycle: the agent collects experience using the
skills it has learned so far, and the extractor uses that experience to update
the library. This mirrors the collection and update cycle of off-policy deep
Q-learning, where an agent stores state--action--reward--next-state transitions
$(s, a, r, s')$ in an experience replay buffer and reuses them to update the
Q-network.

Q-learning agents often use $\epsilon$-greedy action selection to encourage
exploration. In ICSL, the \textbf{randomized skill selector} offers different
subsets of the library to the \textbf{picker} across episodes. This gives a
wider range of skills an opportunity to be selected and evaluated during
rollouts, reducing repeated reliance on a handful of skills.

\subsection{Skill extractors: HT-ICSL and RLM-ICSL}
\label{sec:extractor}

An extractor turns recorded experience into skills that can guide future episodes. The extractor module inputs the environment details, the sequence of observations and
actions, as well as the rewards and outcomes that show how the episode went. Its
output is a list of candidate skills. We represent each skill with five fields: title, applicable state,
content, use/avoid conditions (stored as \code{application\_hint}), and confidence
(Listing~\ref{lst:extractor-schema};
\S\ref{sec:skill} describes each field). Both implementations follow the same
interface:
\[
  \texttt{extract}: \text{list of episodes}
  \longrightarrow \text{list of skills}.
\]

\begin{lstlisting}[style=icqtpy,caption={A typical episode record}]
episode = {
    "id": ..., "outcome": ..., "reward": ...,
    "step_trace": [
        {"observation": ..., "action": ..., "reward": ...,
         "done": ..., "next_observation": ...},
        ...
    ],
}
\end{lstlisting}

\begin{lstlisting}[style=icqtpy,caption={The shared skill format, expressed as the Pydantic schema},captionpos=b,label={lst:extractor-schema}]
class Skill(BaseModel):
    title: str              # short name for the strategy
    applicable_state: str   # situation in which it applies
    content: str            # the reusable lesson or procedure
    application_hint: str   # use/avoid conditions
    confidence: Literal["low", "medium", "high"] = "medium"

class SkillBundle(BaseModel):
    skills: list[Skill] = Field(default_factory=list)
\end{lstlisting}

The two implementations differ in how much structure we impose on extraction.
In HT-ICSL, we use fixed prompts to annotate steps and distill skills from each
episode, then aggregate the per-episode skills into a single list. In RLM-ICSL,
we give the model access to the episode list in a Python REPL and let it choose
how to inspect the experience before returning skills.

\begin{figure}[htbp]
\centering
\includegraphics[width=\linewidth]{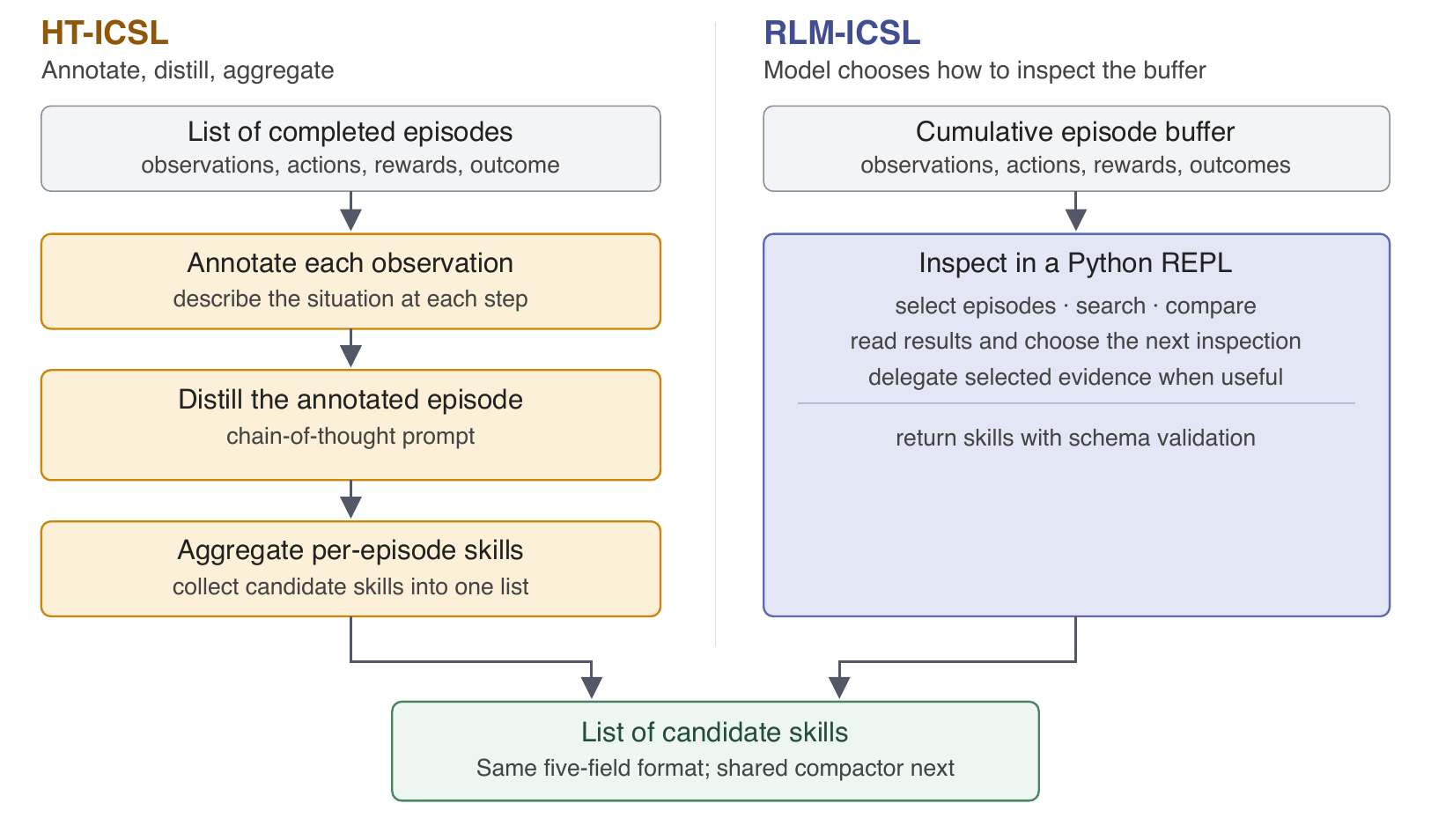}
\caption{Both extractors receive a list of episodes and return candidate skills.
Within HT-ICSL, we annotate steps, distill each episode, and aggregate the skills across multiple episodes.
RLM-ICSL inputs the full episode list and processes it inside a python REPL. Both extractors generate a list of candidate skills.}
\label{fig:extractors}
\end{figure}

Figure~\ref{fig:extractors} shows the two paths.

We write the inputs and outputs of extraction as follows. Let $E_k$ be the new
episodes collected at iteration $k$, and $B_k$ the cumulative buffer. With
$\Vert$ denoting list concatenation,
\begin{align}
B_k &= B_{k-1} \Vert E_k, \qquad B_0 = [\,],
\label{eq:episode-buffer}\\
C_k^{\mathrm{HT}} &= \operatorname{HT}(E_k),
\label{eq:ht-extraction}\\
C_k^{\mathrm{RLM}} &= \operatorname{RLM}(B_k).
\label{eq:rlm-extraction}
\end{align}
Here $\operatorname{HT}$ and $\operatorname{RLM}$ denote the two extractors, and
$C_k$ is the list of candidate skills produced at iteration $k$. We use the new
episodes for HT-ICSL and the cumulative episode buffer for RLM-ICSL.

\begin{figure}[htbp]
\centering
\includegraphics[width=\linewidth]{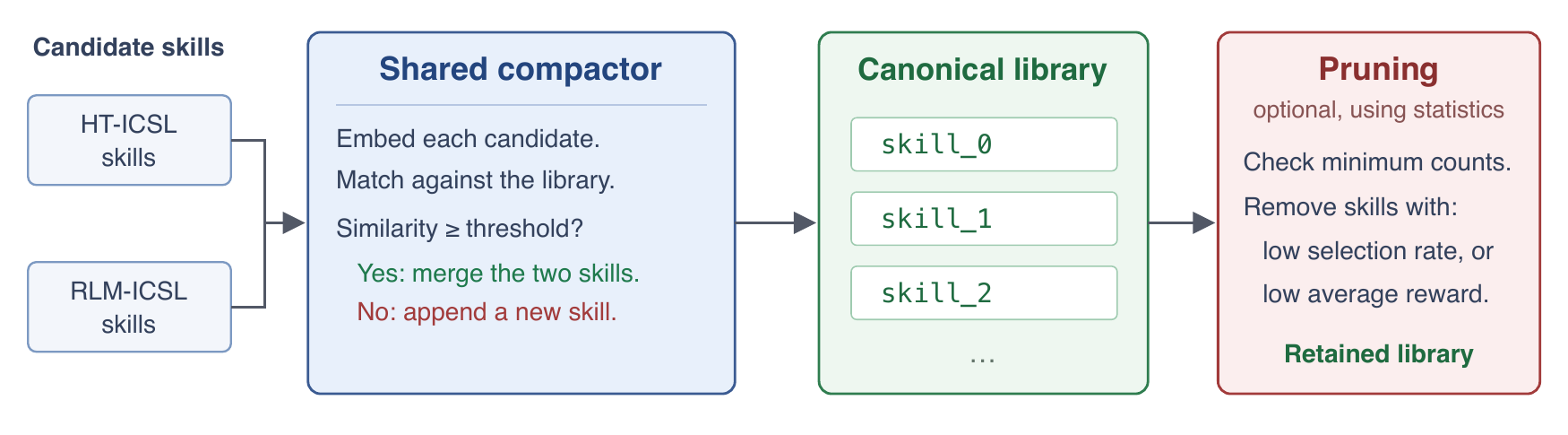}
\caption{Updating the skill library with candidate skills from either extractor.
The shared compactor merges overlapping skills and appends new ones. Optional
pruning uses selection and reward statistics.}
\label{fig:episode-to-library}
\end{figure}

We pass the candidate skills from either extractor to the shared compactor,
which compares them with the existing skill library, merges overlapping skills,
and appends new ones (Figure~\ref{fig:episode-to-library}). This compaction step
updates the library after extraction. Optional pruning uses
recorded selection and outcome statistics to remove skills that meet its
criteria. The merge and pruning rules are described in the compaction section.

\FloatBarrier

\subsubsection{HT-ICSL: hierarchical trajectory ICSL}
\label{sec:ht-extractor}

\begin{figure}[htbp]
\centering
\includegraphics[width=\linewidth]{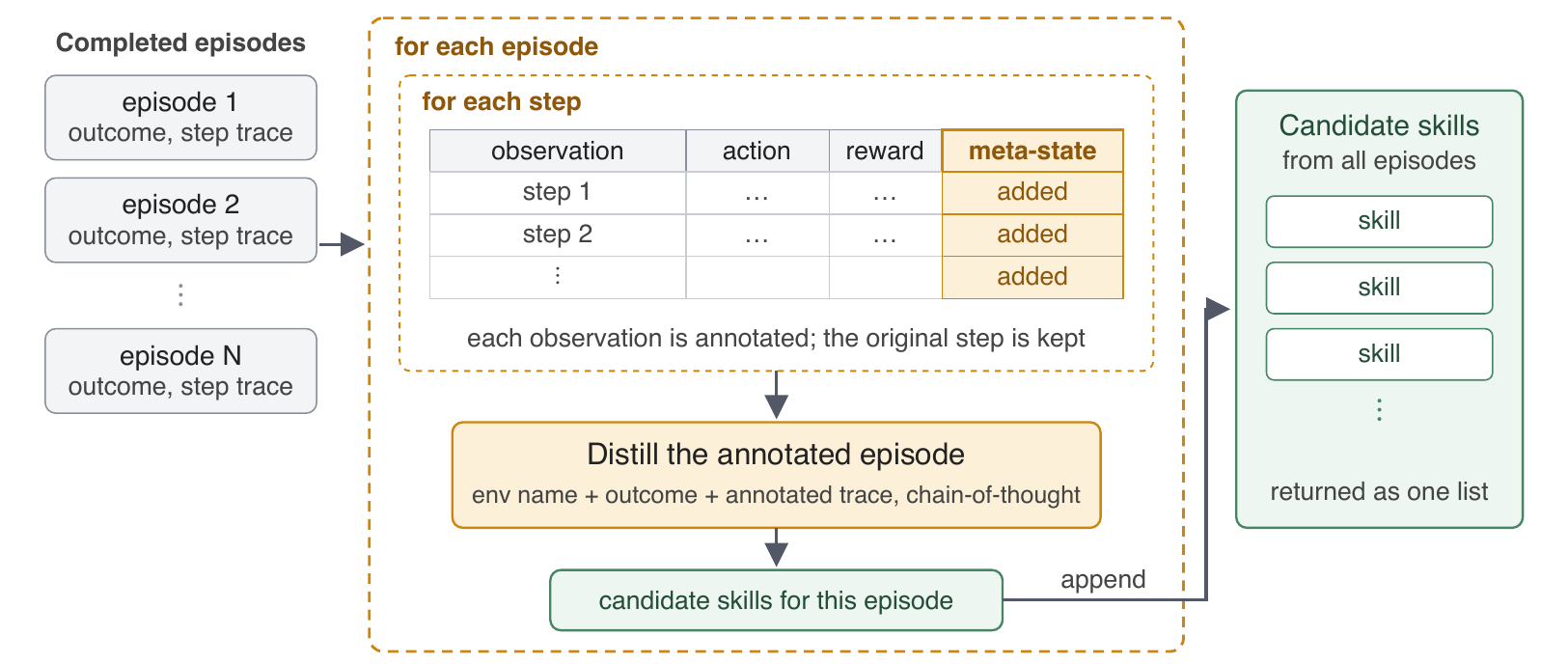}
\caption{HT-ICSL extraction from a list of episodes to a list of candidate
skills. For each episode, every step is annotated with a meta-state alongside
its original observation, action, and reward; the annotated episode is then
distilled, and its candidate skills are appended to a single list.
Serialization and retries are omitted.}
\label{fig:ht-algorithm}
\end{figure}

HT-ICSL processes the episodes one at a time: for each episode it first
annotates every step, then uses the annotated trajectory to distill a set of
candidate skills, and finally adds those candidates to a single list that
collects the skills from every episode, as shown in
Figure~\ref{fig:ht-algorithm}.

The step annotations exist to identify the conditions under which an action is
useful. A raw observation describes a situation only through the objects,
commands, and feedback of one particular environment, whereas extracting a
skill calls for recognizing the more general features of that situation: what
the agent is trying to achieve, how far it has progressed, what opportunities
are open to it, and what could prevent further progress. An LM expresses these
features in a \textit{meta-state}, an environment-agnostic description of the
observed state.

Finding an empty microwave, for example, rules out one search location while
leaving the goal unresolved, and the meta-state records exactly that, as a note
about progress and about the opportunity to check other locations. A different
search can arrive at the same situation with entirely different objects and
places, so making the situation explicit helps the episode distiller connect
the next action and its outcome to conditions that can recur in future
episodes.

We use the same annotation prompt in every environment, which gives a common
way to describe states in terms of goals, risks, opportunities, progress, and
uncertainty, together with a one-sentence summary of the situation
(Appendix~\ref{app:ht-metastate} gives the exact prompt). The annotations do not
replace the original observations but sit alongside them, so that skill
extraction still has access to the concrete actions and feedback of the
episode.

Each episode is then distilled by a chain-of-thought prompt that receives the
environment name, the episode outcome, and the ordered trajectory of
observations, meta-states, actions, and rewards
(Appendix~\ref{app:ht-prompts} reproduces both HT-ICSL prompts). The model reasons first and then writes a JSON list of candidate skills. HT-ICSL does not give the LM access to any additional tools, bash, or REPL.

\FloatBarrier

\subsubsection{RLM-ICSL: recursive-language-model ICSL}
\label{sec:rlm-extractor}

A recursive language model works with a large input through a programming
environment \citep{zhang2025rlm}: the input stays available as data inside that
environment, and the model writes code to inspect selected portions of it. It
reads the execution results, decides what to inspect next, and can hand the
analysis of selected fragments to further model calls, which lets it manage how
much of the source material enters its own context as it works.

RLM-ICSL applies this process to the accumulated episode buffer using
\fastrlm{} \citep{fastrlm}, running one extraction session after each group of
rollouts has finished. The RLM inputs the list of episode interactions as a structured context variable, where each episode contains the sequence of observations, actions, and rewards, lightly compacted to remove repeated text
(Appendix~\ref{app:impl}).  The LM's workflow is not enforced as it is in HT-ICSL: we provide high-level instructions in the system prompt and give it access to Python functions to process the data quickly.

Because the data is live in the REPL, the model can access and filter it
directly using standard Python functions --- selecting the failed episodes, for example, and examining only the
observations around a particular action. The model can issue a \code{print} statement on any Python variable it constructs, and its output is loaded into the LM's context. This allows the LM to read in snippets and statistics that either inform its next inspection or become evidence for a sub-agent to analyze. As is standard with RLMs, overlong outputs are truncated, which stops the LM from loading too much at once and overflowing its context window.

A vanilla RLM ends its session by returning a free-form final answer, which
suits open-ended questions but gives no guarantee that the answer follows the
five-field \code{SkillBundle} format of Listing~\ref{lst:extractor-schema}. We therefore added
\textbf{structured output validation} to the RLM, so that the desired skill structure is
always satisfied. The \code{SkillBundle} schema is
shown to the model at the start of the session, and the value the model finally
returns is checked against it; if the check fails, the model receives the schema
together with the specific validation errors. The model, with its REPL state intact,
can then correct the value and return it again within a retry budget. Irrespective of how the
model explores the episodes, no malformed skills are ever returned downstream.

We expose two optional analysis helpers to the model as ordinary Python
functions in the REPL. The first, \code{grep\_episodes}, searches observations
or actions for a pattern and returns the matching snippets with their episode
and step identifiers, which lets the model locate an error and then inspect the
sequence around it. The second, \code{action\_stats}, counts action commands
across the buffer, grouping their occurrences by whether the containing episode
was won or lost, and can restrict the counts to an action prefix such as
\code{craft}. Together they provide common search and aggregation operations,
so the model does not have to write the same traversal code on every
invocation. The helpers improved RLM-extracted skill libraries on TextCraft but not on
HotPotQA or ALFWorld. A
likely reason lies in the feedback each environment gives when an episode goes
wrong. Most failed TextCraft episodes (46 of 52 in our construction runs)
contain the same informative message, that \textit{``there were not enough items to
craft the target''}, so searching for that string and counting which crafting
commands end in failure points directly at a lesson such as \textit{``check the
inventory before crafting''}. ALFWorld's recurring failure message is not informative, for example ``Nothing
happens'', and a wrong
HotPotQA answer produces no error text at all, which leaves the helpers little
to find in either.

Readers interested in what an actual step of the trace looks like can find
one in Listing~\ref{lst:rlm-inspection}.

\begin{lstlisting}[style=icqtpy,float=!tb,caption={A recorded RLM-ICSL session on TextCraft from our construction runs, trimmed and reformatted; \code{...} marks omissions. The model begins by printing a short summary of every episode, and the REPL returns that output cut to its last 2,000 characters. Only after reading it does the model write its skills, and one of them quotes the command \code{craft 1 white wool using 4 string}, which appears in the output it has just read, to make the point that crafting commands must match the environment's wording exactly. The model inspected the episodes with plain Python and did not call the two helpers, although they were available to it.},captionpos=b,label={lst:rlm-inspection}]
# First block: print a summary of every episode.
episodes = context["episodes"]
print("num episodes", len(episodes))
for ep in episodes:
    print("EP", ep["id"], ep["outcome"], ep["reward"], "steps", len(ep["steps"]))
    print("first obs:", ep["steps"][0]["obs"][:500])
    print("first actions:", [s["action"] for s in ep["steps"][:5]])
    print("---")

# REPL output returned to the model, cut to its last 2,000 characters:
# [TRUNCATED: Last 2000 chars shown].. ting a target item from a fixed recipe set.
# ...
# first actions: ['get 1 orange tulip', 'craft 1 orange dye using 1 orange tulip',
#                 'get 2 white wool', 'get 4 string', 'craft 1 white wool using 4 string']
# ---
# EP 2018 done 0 steps 13
# ...
# EP 2019 win 1 steps 9
# ...

# Final block, written after reading that output (1 of 5 skills shown):
FINAL({"skills": [
    {"title": "Use exact crafting syntax from the environment",
     "content": "The game accepts very specific command strings such as "
                "'craft 1 white wool using 4 string'. Any deviation in item "
                "names, counts, or order can fail. ...",
     ...},
    ...]})
\end{lstlisting}

\subsection{Skill definition}
\label{sec:skill}

\begin{figure}[!htb]
\centering
\includegraphics[width=\linewidth]{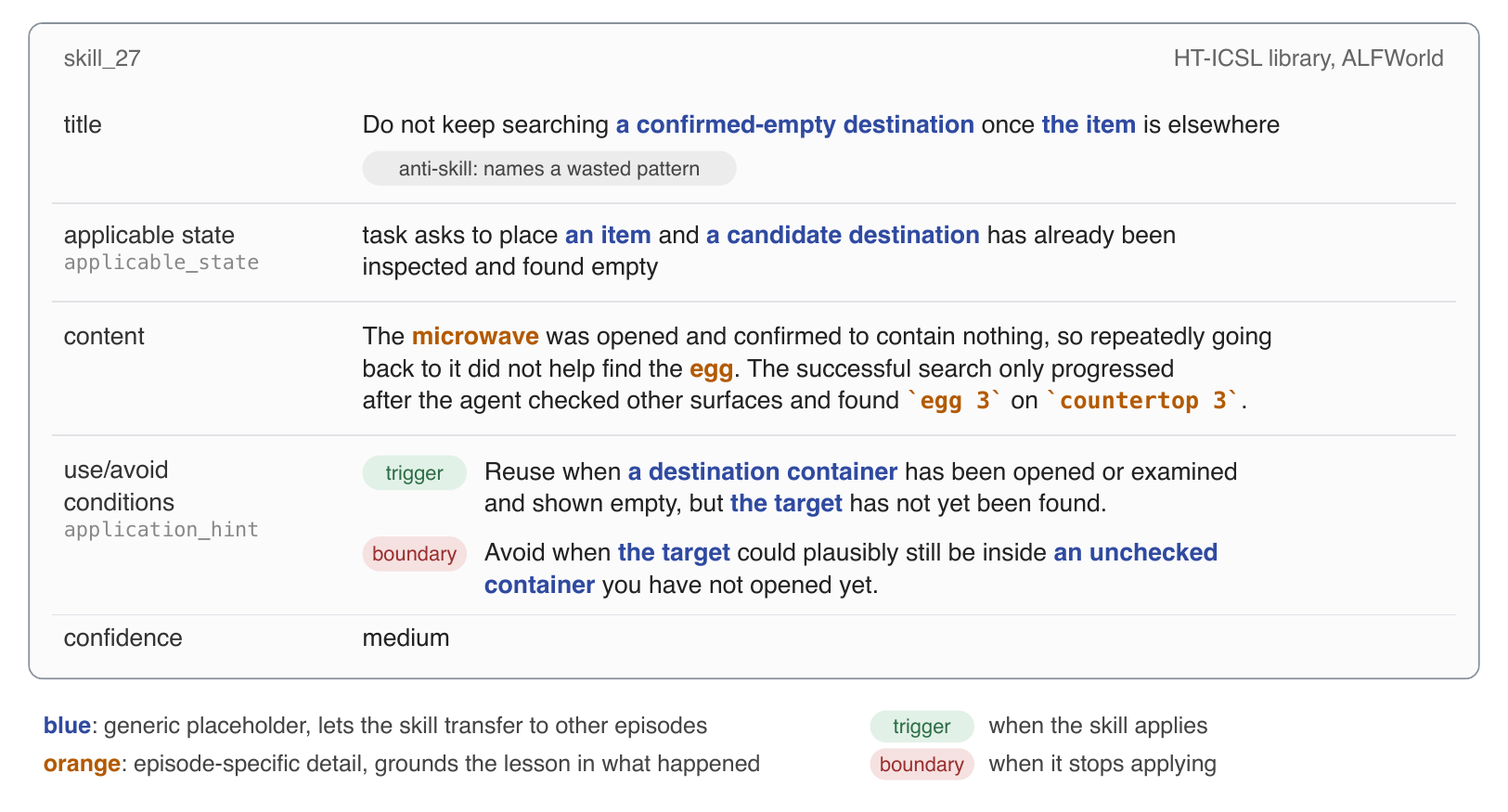}
\caption{A skill from an HT-ICSL library built on ALFWorld. The field text is
reproduced verbatim from the stored library, apart from one implementation-only
field (Appendix~\ref{app:ht-distill}); colour and tags are added for
illustration. The identifier is assigned by the library when the skill is added;
the other fields are written by the extractor.}
\label{fig:skill-example}
\end{figure}

Both extractors return skills in the same five-field format, and both are given
the same written guidance about what each field should contain
(Appendix~\ref{app:ht-distill}), so a skill reads
the same way whichever extractor produced it. Figure~\ref{fig:skill-example}
shows one skill from an HT-ICSL library built on ALFWorld, the
empty-microwave lesson from the episode described in \S\ref{sec:intro},
as it is stored in the library.

Three of the fields are free text and make up the skill's body: the \textit{title} contains
the strategy in a few words, the
\textit{content} is the main skill body and carries the substantive lesson or procedure containing detailed information, and the \textit{use/avoid conditions}
contain when to apply the skill and when to avoid it. The confidence field holds the extractor's own judgment of how strongly the
evidence supports the skill, as low, medium, or high. Finally, \textit{applicable state} contains information about the specific environment states or situations where the given skill should be applied.

We also instruct the extractor how general each field should be. For example, the \textit{title},
\textit{applicable state}, and \textit{use/avoid conditions} are written with placeholders such as
``the target item'' rather than specific objects of one episode, while the content may
quote specific objects and commands (blue and orange in
Figure~\ref{fig:skill-example}), so that a skill transfers beyond its
episode without losing the detail that makes it actionable. The two extractors are also prompted to 
cite evidence directly from the trajectory while generating skills --- a way to encourage the model
to ground every generated skill directly from the observed trajectories. The exact
prompts used by both extractors are reproduced in the appendix:
Appendix~\ref{app:ht-prompts} for HT-ICSL and Appendix~\ref{app:rlm-prompts} for
RLM-ICSL. Appendix~\ref{app:worked-example} follows one recorded ALFWorld
episode to the skill HT-ICSL extracted from it.

\subsection{Compaction: merging, picking, and pruning}
\label{sec:dedup}

As rollouts continue, the extractor keeps proposing candidate skills, but many of
them may repeat a lesson the library already holds. The library
therefore needs maintenance while it is being built, and ICSL handles this in
three steps: the \textbf{compactor} merges repeated candidates into existing skills, the
\textbf{picker} decides which skills each new episode can use, and a \textbf{pruning} pass at the
end of the run removes skills that were rarely chosen or did not help.

Every candidate is compared with the skills already in the library before it is
added. The \textbf{compactor} embeds the candidate's text and computes its cosine
similarity to every existing skill. If the closest existing skill is similar
enough, a language model decides whether to merge the two into one skill or add the candidate as a new
skill into the library. The merge prompt asks the model to keep the substantive lesson of both
skills, to make the result at least as broadly applicable as either of them, and
to drop the surface details on which they differ.
Merging was most common on TextCraft, where episodes keep returning to the same
crafting situations, and least common on HotPotQA, where each question poses a
different problem.

The \textbf{picker} is a language-model prompt that decides which
skills to load at the start of each episode. As described
in \S\ref{sec:framework}, every episode is offered a random subset of the library, and a language model chooses
which skills from this random subset to select for the episode.
The picker reads the opening observation, loads the few offered skills that look
relevant, and keeps that choice for the whole episode. Offering the random subset ensures that 
the picker cannot choose the same set of skills over and over, and there is enough exploration
of all skills in the library.

While episodes run, we additionally record the performance of each loaded skill. For each skill, we measure 
(a) how often the skill was picked by the picker, and (b) how often the picked skill led to successful episodes.
These metrics are used to prune out under-performing skills from the library. \textbf{Pruning} runs once after each merge step and removes skills that were offered enough times but were either
picked in only a small share of those offers or picked in episodes with a low average reward.

\FloatBarrier

\section{Inference and experiments}
\label{sec:inference}

Once we have built a skill library, we freeze it and use it on new episodes for benchmarking.
To evaluate the effectiveness of a skill library, we test with two inference harnesses: the \textbf{all-in-system},
which supplies every skill upfront, and \textbf{ReAct + \code{lookup\_skill}} which
lets the actor fetch skills as it needs them.

\subsection{The inference loop and harnesses}
\label{sec:harness}

At the start of each episode, we reset the environment and the actor's episode
history, and load the frozen library through the chosen harness. The actor
reads the opening observation and chooses an environment action. The
environment executes that action and returns a new observation and reward,
which become part of the episode history. We repeat this loop until the task
ends or the environment-action budget is exhausted, then record the score.
The library stays unchanged across evaluation episodes.

The two harnesses differ in how it lets the actor LM consumes the skill library.
In the \textbf{all-in system}, we place the full library in the actor's system prompt, with each skill's
header followed by its body. Every
skill is available throughout the episode, so the actor can use a different
skill as the situation changes without making a lookup call. The cost is that
the full library occupies prompt space on every action decision.

Under the \textbf{ReAct} \citep{yao2023react} system, we put a catalog of skills in the system
prompt and keep their bodies available through a tool named \code{lookup\_skill}. Before
choosing an environment action, the actor can read the catalog, request a skill
by its identifier, and reason over the returned body. 

We retain recently fetched skills in the actor's context for later steps of
the same episode. This lets it continue following a skill without fetching it
again on every step, while still looking up another skill when the observation
calls for one.

\subsection{Frontmatter}
\label{sec:frontmatter}

\begin{figure}[!htb]
\centering
\includegraphics[width=\linewidth]{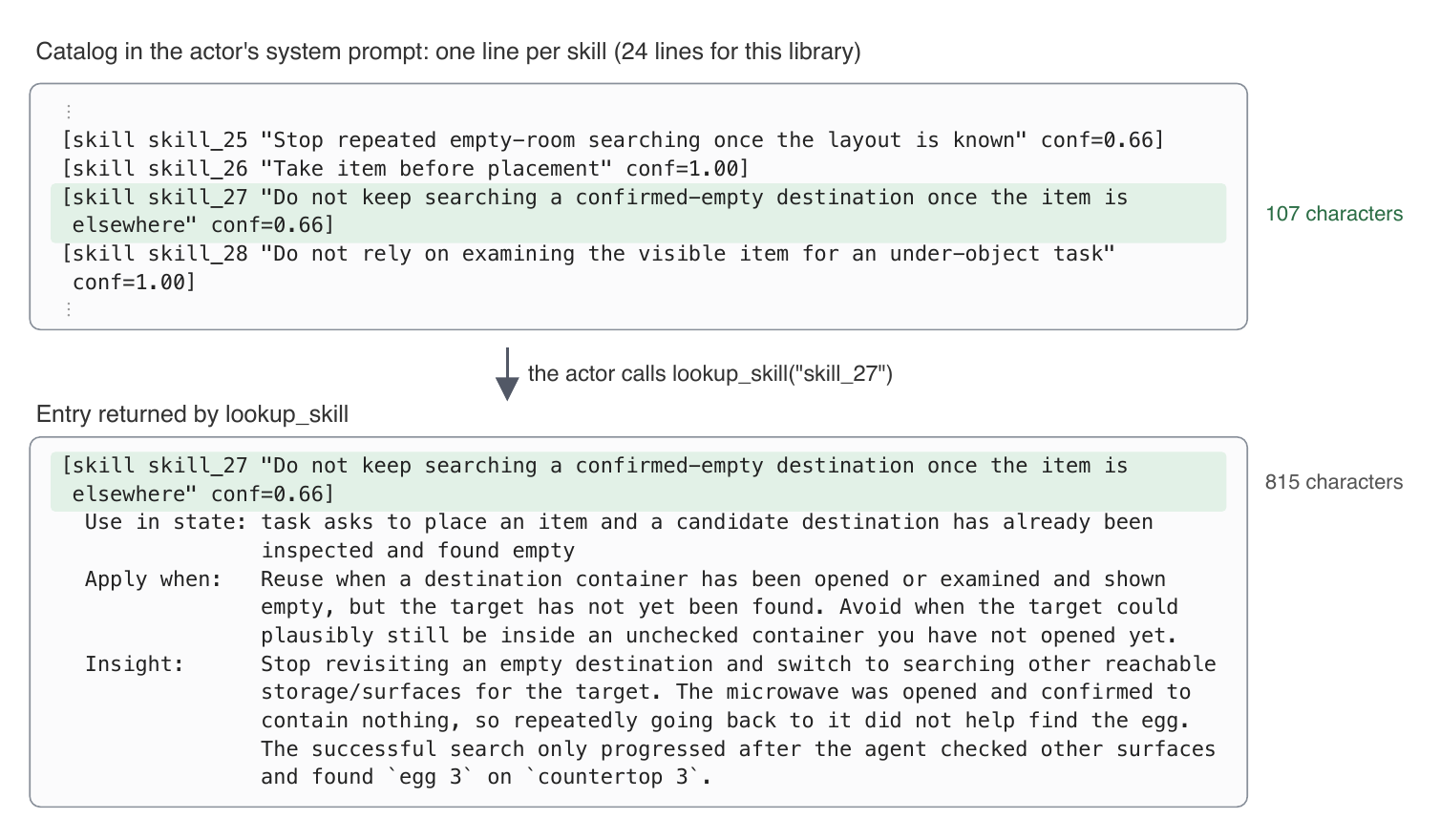}
\caption{The ReAct catalog and the entry returned for one of its lines, for the
HT-ICSL ALFWorld library of Figure~\ref{fig:skill-example} using FM2 frontmatter.
Text is exactly as the actor receives it, and the highlighted lines are the
skill's frontmatter. In the returned entry, \code{Apply when} holds the use/avoid
conditions and \code{Insight} the content (Appendix~\ref{app:ht-distill}).}
\label{fig:catalog-lookup}
\end{figure}

We use \textit{frontmatter} as a short skill header containing its identifier,
title, confidence, and optionally its applicable state. Under ReAct, these
headers form the catalog the actor reads to decide which skills to fetch
(Figure~\ref{fig:catalog-lookup}).
Under all-in-system, each header labels a skill whose full body is already in
the prompt. We evaluate four frontmatter variants in an ablation study
(Section~\ref{sec:fm-ablation}):
FM0 uses categorical confidence; FM1 adds a leading applicable-state prefix;
FM2 displays low, medium, and high confidence as 0.33, 0.66, and 1.00; and FM3
combines the state prefix with numeric confidence. We use FM2 by default.
These numbers represent the extractor's confidence labels. In FM1 and FM3,
the state moves from the body into the header, making it visible before a
ReAct lookup; the skill's content and use/avoid conditions remain unchanged.
Listing~\ref{lst:frontmatter-variants} shows all four variants for the same skill.

\begin{lstlisting}[style=icqttext,float=!htbp,caption={Four frontmatter variants for \code{skill\_27}. The text comes from the same stored skill; line breaks are added for readability. The corresponding full FM2 entry appears in Figure~\ref{fig:catalog-lookup}.},captionpos=b,label={lst:frontmatter-variants}]
FM0: categorical confidence
[skill skill_27 "Do not keep searching a confirmed-empty destination once the item is elsewhere" conf=medium]

FM1: state prefix
[when: task asks to place an item and a candidate destination has already been inspected and found empty]
[skill skill_27 "Do not keep searching a confirmed-empty destination once the item is elsewhere" conf=medium]

FM2: numeric confidence (default)
[skill skill_27 "Do not keep searching a confirmed-empty destination once the item is elsewhere" conf=0.66]

FM3: state prefix and numeric confidence
[when: task asks to place an item and a candidate destination has already been inspected and found empty]
[skill skill_27 "Do not keep searching a confirmed-empty destination once the item is elsewhere" conf=0.66]
\end{lstlisting}

\FloatBarrier

\subsection{Experimental setup}
\label{sec:protocol}

We evaluate on HotPotQA \citep{yang2018hotpotqa}, TextCraft
\citep{prasad2023adapt}, and ALFWorld \citep{shridhar2021alfworld}.
HotPotQA asks the actor to combine evidence from passages to answer a question.
TextCraft asks it to collect materials and follow recipes to craft a target
item. ALFWorld asks it to complete household tasks through text commands,
such as finding, heating, and placing an object. We measure answer F1 on
HotPotQA, which gives partial credit for token overlap with the reference
answer, and the fraction of tasks completed on TextCraft and ALFWorld.

Our main actor is \code{gemini-2.5-flash}, and the skill distillation model is
\code{gpt-5.4-mini}. We keep the actor, evaluation tasks, and environment-action
budgets fixed when comparing the two extractors' libraries under a given
harness. Evaluation seeds are disjoint from the seeds used to construct the
libraries. We report the no-skills baseline alongside the learned libraries,
and compare against Training-Free GRPO and SkillOpt using the same evaluation
tasks and actor LM.

To study the performance of each extractor (HT-ICSL and RLM-ICSL) we run them independently on the 3
environments and create skill libraries. To account for LM stochasticity during rollouts and skill
extraction, we repeat each experiment 3 times. We test each resulting library separately on a group of 32 held-out
tasks per environment under both harnesses (all-in-system and ReAct), then report the mean and spread across runs.
This reduces reliance on any single run and shows how consistently each
extractor produces useful skills.

Our held-out HotPotQA questions are labeled \textit{hard}. In TextCraft,
difficulty is measured by crafting-tree depth: deeper trees require longer
chains of dependent crafting steps. We use depth-3 tasks for the
repeated-library evaluation and both depth-2 and depth-3 tasks for the
broader method comparison.

\begin{table}[htbp]
\centering
\small
\begin{tabular}{@{}llc@{}}
\toprule
\textbf{Environment} & \textbf{Metric} & \textbf{Action budget} \\
\midrule
HotPotQA & Answer F1 & 8 \\
TextCraft & Task success rate & 16 \\
ALFWorld & Task success rate & 25 \\
\bottomrule
\end{tabular}
\caption{Evaluation settings for the three independently constructed libraries
per extractor and environment. Each library uses both harnesses with FM2
frontmatter. Action budgets count environment actions.}
\label{tab:eval-setup}
\end{table}

Our experiments are designed to answer the following questions:
\begin{itemize}[leftmargin=*,nosep]
  \item whether our extractor learned skills improve over the no-skills actor,
  \item how HT-ICSL and RLM-ICSL differ in their extracted skills,
  \item how our extracted skill library compares with the other training-free methods.
\end{itemize}

We also examine the variation across independently
constructed libraries, the token cost of construction, how the libraries
transfer to recent small actors, and how varying the frontmatter can impact performance for the ReAct harness.

\FloatBarrier

\section{Results}
\label{sec:results}

\subsection{Comparison with the no-skills baseline}
\label{sec:agnostic}

We first compare the actor with and without a learned skill library. We use
all-in-system for this comparison, so the actor receives the full library
without a separate selection step. Table~\ref{tab:baseline} reports the best
ICSL library on 96 held-out seeds per environment, using
\code{gemini-2.5-flash} and FM2 frontmatter.

\begin{table}[htbp]
\centering
\small
\begin{tabular}{lccc}
\toprule
\textbf{Environment} & \textbf{No skills} & \textbf{ICSL (all-in)} & $\Delta$ \\
\midrule
HotPotQA  & \textbf{0.828} & 0.825 & $-0.003$ \\
TextCraft & 0.740 & \textbf{0.844} & $+0.104$ \\
ALFWorld  & 0.323 & \textbf{0.583} & $+0.260$ \\
\bottomrule
\end{tabular}
\caption{Performance with and without learned skills on 96 held-out seeds.
Scores are answer F1 for HotPotQA and task success rate for TextCraft and
ALFWorld. The ICSL column uses the best library for each environment; all
three are HT-ICSL libraries in this comparison. We used \code{gemini-2.5-flash} in these experiments}
\label{tab:baseline}
\end{table}

The learned libraries improve performance on TextCraft and ALFWorld, where
completing a task requires a sequence of environment actions. On HotPotQA,
the best library gives a similar answer F1 to the no-skills actor.
We compare the two extractors separately below.

\FloatBarrier
\subsection{Distillation cost: measured token usage}
\label{sec:cost}

RLM-ICSL builds libraries at lower extraction cost in all three environments.
The largest reduction is on ALFWorld: \$0.28 per library compared with
\$5.62 for HT-ICSL, or roughly 20 times lower cost. Both extractors use
\code{gpt-5.4-mini}. Table~\ref{tab:cost} reports mean token usage and
estimated cost over three construction runs per environment, including
HT-ICSL's observation annotations and RLM-ICSL's inspection calls. These
totals exclude environment rollouts, shared library maintenance, and evaluation.

\begin{table}[htbp]
\centering
\footnotesize
\begin{tabular}{llrrrr}
\toprule
\textbf{Environment} & \textbf{Extractor} & \textbf{Prompt} & \textbf{Completion} & \textbf{Cached} & \textbf{Cost} \\
\midrule
HotPotQA & HT-ICSL & 239{,}212 & 22{,}917 & 16{,}896 & \$0.27 \\
 & RLM-ICSL & 204{,}066 & 32{,}443 & 116{,}224 & \$0.22 \\
TextCraft & HT-ICSL & 1{,}280{,}442 & 127{,}487 & 71{,}808 & \$1.49 \\
 & RLM-ICSL & 705{,}611 & 77{,}820 & 463{,}488 & \$0.57 \\
ALFWorld & HT-ICSL & 8{,}574{,}362 & 60{,}920 & 1{,}609{,}728 & \$5.62 \\
 & RLM-ICSL & 266{,}620 & 40{,}003 & 144{,}768 & \$0.28 \\
\bottomrule
\end{tabular}
\caption{Mean extraction tokens and estimated cost per library over three
runs. Cached tokens are a subset of prompt tokens. Cost assumes \$0.75 per
million uncached input tokens, \$4.50 per million output tokens, and \$0.075
per million cached input tokens.}
\label{tab:cost}
\end{table}

The difference follows from how we read the episodes. In HT-ICSL, we
annotate every observation and then read the annotated episode to extract
skills. When observations contain accumulated history, earlier interactions
are processed repeatedly. In RLM-ICSL, we keep the episode buffer in Python
and let the model search, filter, and compare episodes before reading selected
snippets or summaries. This reduces the amount of repeated text entering the
model's context. A larger fraction of RLM-ICSL's prompt tokens is also cached,
which further reduces its cost.

Selective inspection may also explain why useful skills survive this reduction
in token usage. To extract a lesson, the model needs evidence connecting an
action to its outcome and the situation in which it applies. It can locate
that evidence across episodes without reading every observation in full.
We interpret this as a way to spend fewer tokens on repeated history while
retaining the evidence needed to write a skill.

The lower cost accompanies competitive performance
(Table~\ref{tab:extractor-environments}). Under ReAct, the selected RLM-ICSL
libraries score higher than HT-ICSL in all three environments; on ALFWorld,
the scores are 0.469 and 0.385 respectively. HT-ICSL leads under all-in-system,
including 0.583 versus 0.427 on ALFWorld. The tradeoff between extraction cost
and task performance is most favorable to RLM-ICSL under ReAct, where it
combines lower extraction cost with higher task performance.

\FloatBarrier
\subsection{HT-ICSL versus RLM-ICSL}
\label{sec:closerlook}

The choice of extractor changes both the skills in the library and how useful
they are to a particular actor. We first compare HT-ICSL and RLM-ICSL across
all three environments with \code{gemini-2.5-flash}
(Table~\ref{tab:extractor-environments}). We report the selected libraries'
scores on 96 held-out tasks per environment.

\begin{table}[htbp]
\centering
\small
\begin{tabular}{llcc}
\toprule
\textbf{Environment} & \textbf{Harness} & \textbf{HT-ICSL} & \textbf{RLM-ICSL} \\
\midrule
\multirow{3}{*}{HotPotQA} & No skills & \multicolumn{2}{c}{0.828} \\
 & All-in-system & 0.825 & 0.789 \\
 & ReAct & 0.793 & 0.795 \\
\midrule
\multirow{3}{*}{TextCraft} & No skills & \multicolumn{2}{c}{0.740} \\
 & All-in-system & 0.844 & 0.820 \\
 & ReAct & 0.812 & 0.823 \\
\midrule
\multirow{3}{*}{ALFWorld} & No skills & \multicolumn{2}{c}{0.323} \\
 & All-in-system & 0.583 & 0.427 \\
 & ReAct & 0.385 & 0.469 \\
\bottomrule
\end{tabular}
\caption{Performance of the selected libraries on 96 held-out tasks,
using \code{gemini-2.5-flash} and FM2 frontmatter. Scores are answer F1 for
HotPotQA and success rate for TextCraft and ALFWorld. Each no-skills score
comes from a separate reference run on the same 96 held-out tasks and applies
to both extractors. Figure~\ref{fig:agnostic} shows the spread across library
construction runs.}
\label{tab:extractor-environments}
\end{table}

The two extractors have similar scores on HotPotQA and TextCraft. The
largest difference is on ALFWorld under all-in-system, where HT-ICSL leads
by 0.156. Under ReAct, RLM-ICSL has the higher ALFWorld score. We examine the
variation across construction runs in Section~\ref{sec:diststab}.

To examine how the actor affects this comparison, we evaluate frozen
ALFWorld libraries with two
LMs of different strengths (the weaker \code{gemini-2.5-flash}, and the stronger \code{gemini-3-flash-preview}) under both harnesses (\textbf{all-in} and \textbf{ReAct}). ALFWorld has the lowest no-skills score in our
main comparison, leaving substantial room for a library to help.

\begin{table}[htbp]
\centering
\small
\begin{tabular}{@{}llcc@{}}
\toprule
\textbf{Actor} & \textbf{Harness} & \textbf{HT-ICSL} & \textbf{RLM-ICSL} \\
\midrule
\multirow{3}{*}{\code{gemini-2.5-flash}} & No skills & \multicolumn{2}{c}{0.323} \\
 & All-in-system & 0.583 & 0.427 \\
 & ReAct & 0.385 & 0.469 \\
\midrule
\multirow{3}{*}{\code{gemini-3-flash-preview}} & No skills & \multicolumn{2}{c}{0.406} \\
 & All-in-system & 0.781 & 0.594 \\
 & ReAct & 0.781 & 0.875 \\
\bottomrule
\end{tabular}
\caption{ALFWorld success rate with two actors.
Each evaluation uses a 25-action budget;
skills use FM2 frontmatter. Each no-skills row reports a separate reference
run for that actor without a library or skill-lookup tool.}
\label{tab:closerlook}
\end{table}

HT-ICSL with all-in-system gives the highest score for \code{gemini-2.5-flash}
(Table~\ref{tab:closerlook}),
while RLM-ICSL with ReAct gives the highest score for \code{gemini-3-flash-preview}.

\begin{figure}[htbp]
\centering
\includegraphics[width=\linewidth]{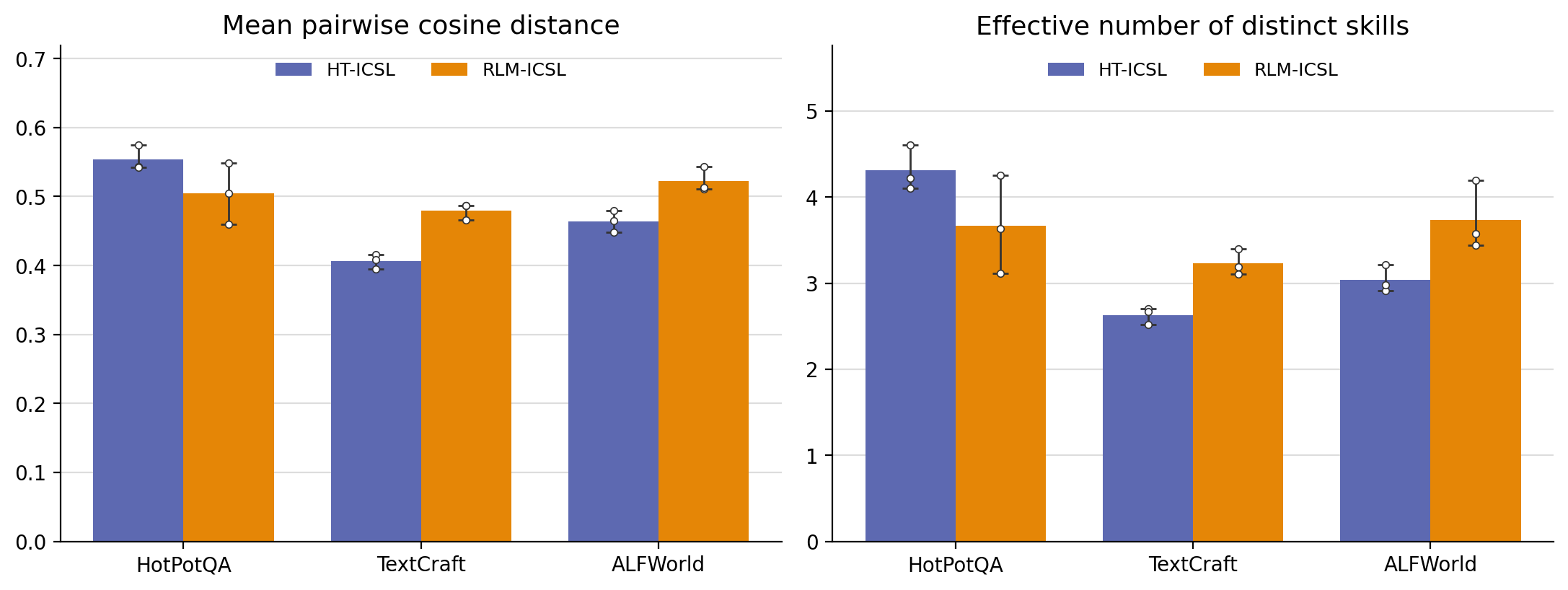}
\caption{Within-library diversity over three library samples per extractor
and environment. We measure mean pairwise cosine distance and effective
distinct skills (the participation ratio of the embedding Gram spectrum),
using \code{text-embedding-3-small}. Bars show means, whiskers show the
min--max range, and dots show individual libraries.}
\label{fig:skilldiv}
\end{figure}

We also compare library content across three independently constructed
libraries per extractor and environment. Figure~\ref{fig:skilldiv} measures
how different the skills are from one another using their embeddings.
RLM-ICSL produces more diverse libraries on TextCraft and ALFWorld in every
sample. On HotPotQA, the direction reverses: HT-ICSL has greater diversity
in each paired sample. Broader coverage is therefore an environment-dependent
difference between the extractors.

\begin{figure}[htbp]
\centering
\includegraphics[width=\linewidth]{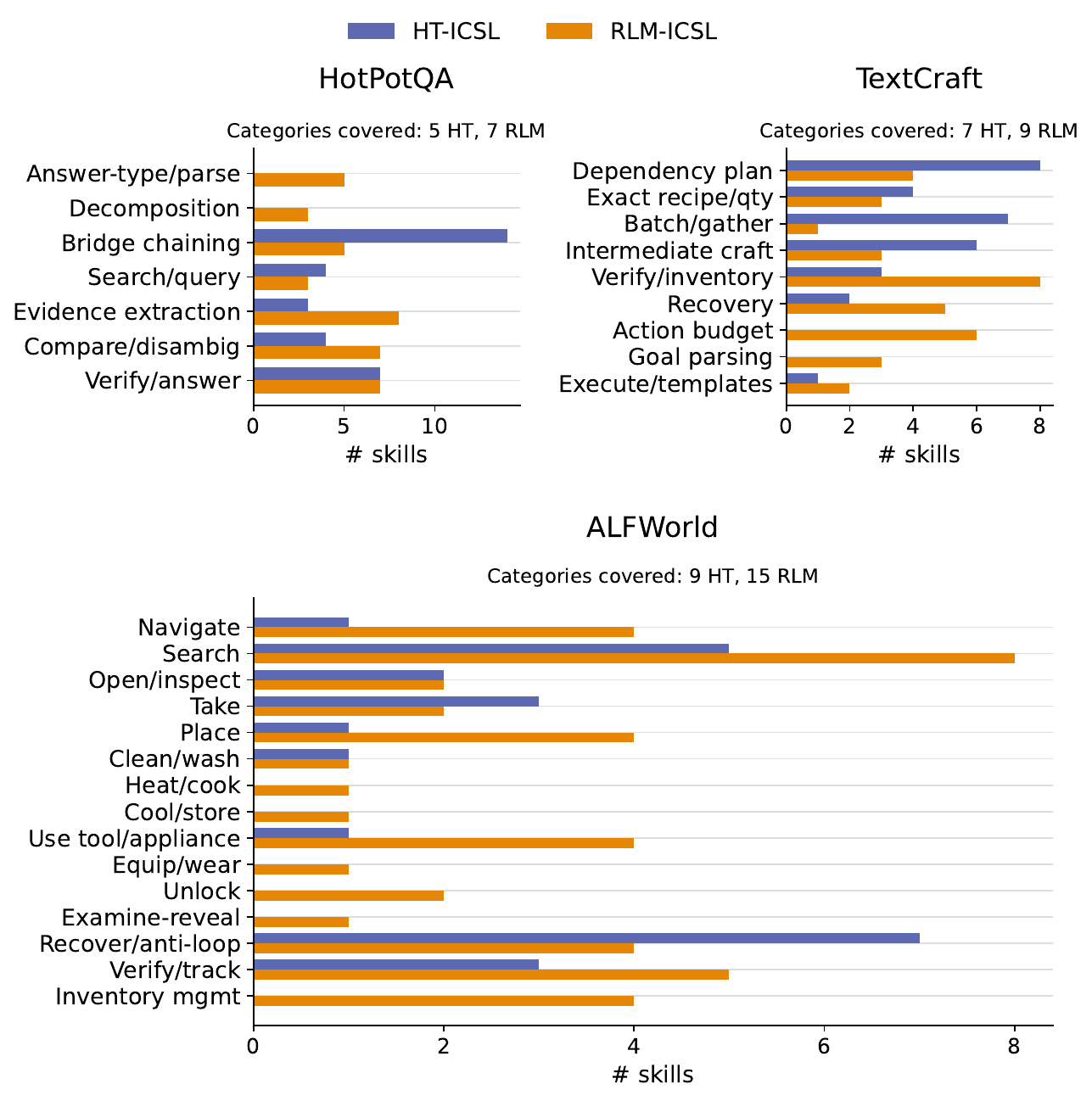}
\caption{Behavior categories in one library per extractor and environment.
We assigned each skill to one category by hand after construction. The
categories are an analysis aid, not part of the algorithm; the other two
library samples were not labeled.}
\label{fig:skillbuckets}
\end{figure}

To see what these differences mean in terms of skills, we assign each skill
in one library per extractor and environment to a behavior category
(Figure~\ref{fig:skillbuckets}). In the ALFWorld sample, HT-ICSL concentrates
roughly half its skills on search and recovery, while RLM-ICSL covers more
task types: 15 categories compared with 9. In the TextCraft sample, RLM-ICSL
also includes categories absent from HT-ICSL, such as action-budget management
and goal parsing. These categories help describe the sampled libraries;
they are not used during construction or inference.

The content analysis suggests one reason the libraries may behave differently
under the two harnesses: ReAct can fetch individual skills from a library
covering many situations, whereas all-in-system exposes every skill at once.
The results do not isolate this explanation from other differences, such as
library size and skill wording.

\FloatBarrier
\subsection{Comparison with other training-free methods}
\label{sec:headtohead}

We compare ICSL with two contemporary training-free skill library distillation methods: Training-Free GRPO \citep{youtuagent2025tfgrpo} and
SkillOpt \citep{yang2026skillopt}. We use
\code{gpt-5.4-mini} for skill construction in all methods, then evaluate their
skills with the same \code{gemini-2.5-flash} actor on 96 held-out seeds per
environment. We present each method's skills with FM2 frontmatter and
evaluate them under both harnesses.

\begin{table}[htbp]
\centering
\small
\begin{tabular}{llcccc}
\toprule
\textbf{Harness} & \textbf{Environment} & \textbf{HT-ICSL} & \textbf{RLM-ICSL} & \textbf{TF-GRPO} & \textbf{SkillOpt} \\
\midrule
\multirow{3}{*}{ReAct}
 & HotPotQA & 0.793 & \textbf{0.795} & \textbf{0.795} & 0.787 \\
 & TextCraft & 0.812 & \textbf{0.823} & 0.781 & 0.781 \\
 & ALFWorld & 0.385 & \textbf{0.469} & 0.354 & 0.385 \\
\midrule
\multirow{3}{*}{All-in-system}
 & HotPotQA & \textbf{0.825} & 0.789 & 0.794 & 0.794 \\
 & TextCraft & \textbf{0.844} & 0.820 & 0.771 & 0.771 \\
 & ALFWorld & \textbf{0.583} & 0.427 & 0.365 & 0.427 \\
\bottomrule
\end{tabular}
\caption{Comparison on 96 held-out seeds per environment. TF-GRPO denotes
Training-Free GRPO. Scores are answer F1 for HotPotQA and success rate for
TextCraft and ALFWorld. Bold marks the highest score in each row.}
\label{tab:headtohead}
\end{table}

An ICSL variant leads in five of the six environment--harness combinations
and ties for the lead on HotPotQA under ReAct. RLM-ICSL gives the higher ICSL
score under ReAct in all three environments, while HT-ICSL leads under
all-in-system. The largest separation is on ALFWorld, where HT-ICSL reaches
0.583 under all-in-system, compared with 0.427 for RLM-ICSL and SkillOpt and
0.365 for Training-Free GRPO.

\begin{figure}[htbp]
\centering
\includegraphics[width=\linewidth]{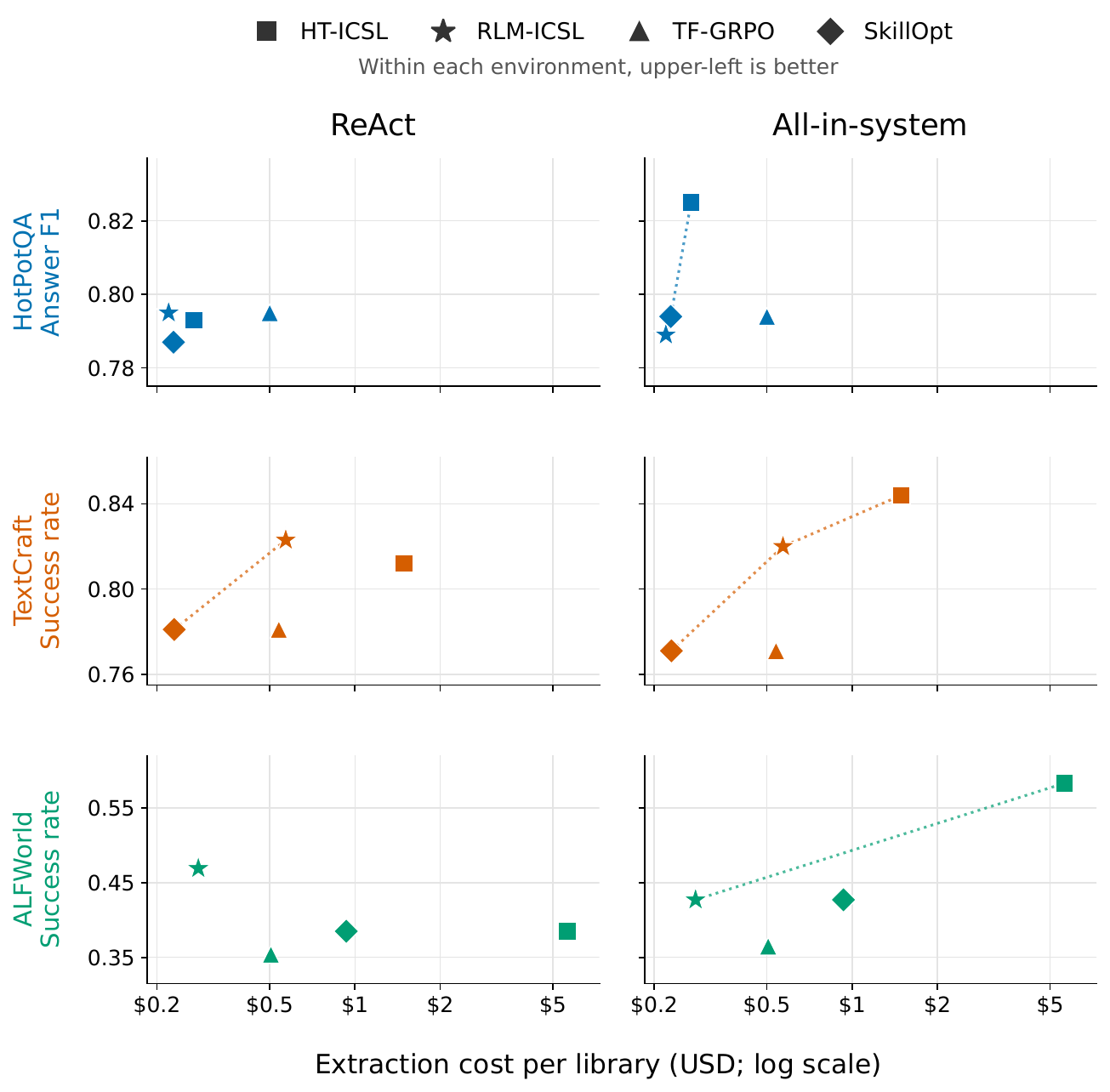}
\caption{Extraction cost versus performance on the 96-task evaluations in
Table~\ref{tab:headtohead}. Symbols identify algorithms and colors identify
environments; compare points within each panel. The cost axis is logarithmic,
and the score scale differs by environment. Dotted lines connect methods on
the observed cost--performance frontier. ICSL costs are the three-run means
in Table~\ref{tab:cost}; Training-Free GRPO and SkillOpt costs come from one
new extraction run per environment on saved trajectories. Costs and scores
therefore summarize separate runs, rather than paired measurements of the
same libraries. Costs exclude actor rollouts and evaluation.}
\label{fig:cost-performance}
\end{figure}

Figure~\ref{fig:cost-performance} compares these scores with each method's
extraction cost. RLM-ICSL offers a favorable cost--performance
tradeoff in every environment: no other method matches or exceeds its score
at a lower extraction cost under either harness. The advantage is clearest
under ReAct. On HotPotQA and ALFWorld, RLM-ICSL has the lowest extraction
cost and the highest score, tied with Training-Free GRPO on HotPotQA.
On TextCraft, SkillOpt is cheaper, while RLM-ICSL achieves the highest score.
Under all-in-system, HT-ICSL achieves higher scores at higher extraction cost.

For TextCraft, we also examine tasks by crafting-tree depth
(Table~\ref{tab:tc-depth}). Depth-3 tasks require more dependent crafting
steps than depth-2 tasks. Under all-in-system, both ICSL libraries have a
larger advantage over the comparison methods on the depth-3 tasks. Under
ReAct, the differences on those tasks are smaller: HT-ICSL leads at 0.625,
while RLM-ICSL and Training-Free GRPO both score 0.594.

\begin{table}[htbp]
\centering
\small
\begin{tabular}{llcccc}
\toprule
\textbf{Depth} & \textbf{Harness} & \textbf{HT-ICSL} & \textbf{RLM-ICSL} & \textbf{TF-GRPO} & \textbf{SkillOpt} \\
\midrule
\multirow{2}{*}{3} & All-in-system & 0.688 & \textbf{0.710} & 0.562 & 0.531 \\
 & ReAct & \textbf{0.625} & 0.594 & 0.594 & 0.531 \\
\midrule
\multirow{2}{*}{2} & All-in-system & \textbf{1.000} & 0.938 & 0.906 & \textbf{1.000} \\
 & ReAct & 0.969 & \textbf{1.000} & 0.906 & 0.969 \\
\bottomrule
\end{tabular}
\caption{TextCraft success rate by crafting-tree depth
\citep{prasad2023adapt}, with 32 evaluation tasks per cell.}
\label{tab:tc-depth}
\end{table}

\FloatBarrier
\subsection{Variation across library construction runs}
\label{sec:diststab}

\begin{figure}[htbp]
\centering
\includegraphics[width=\linewidth]{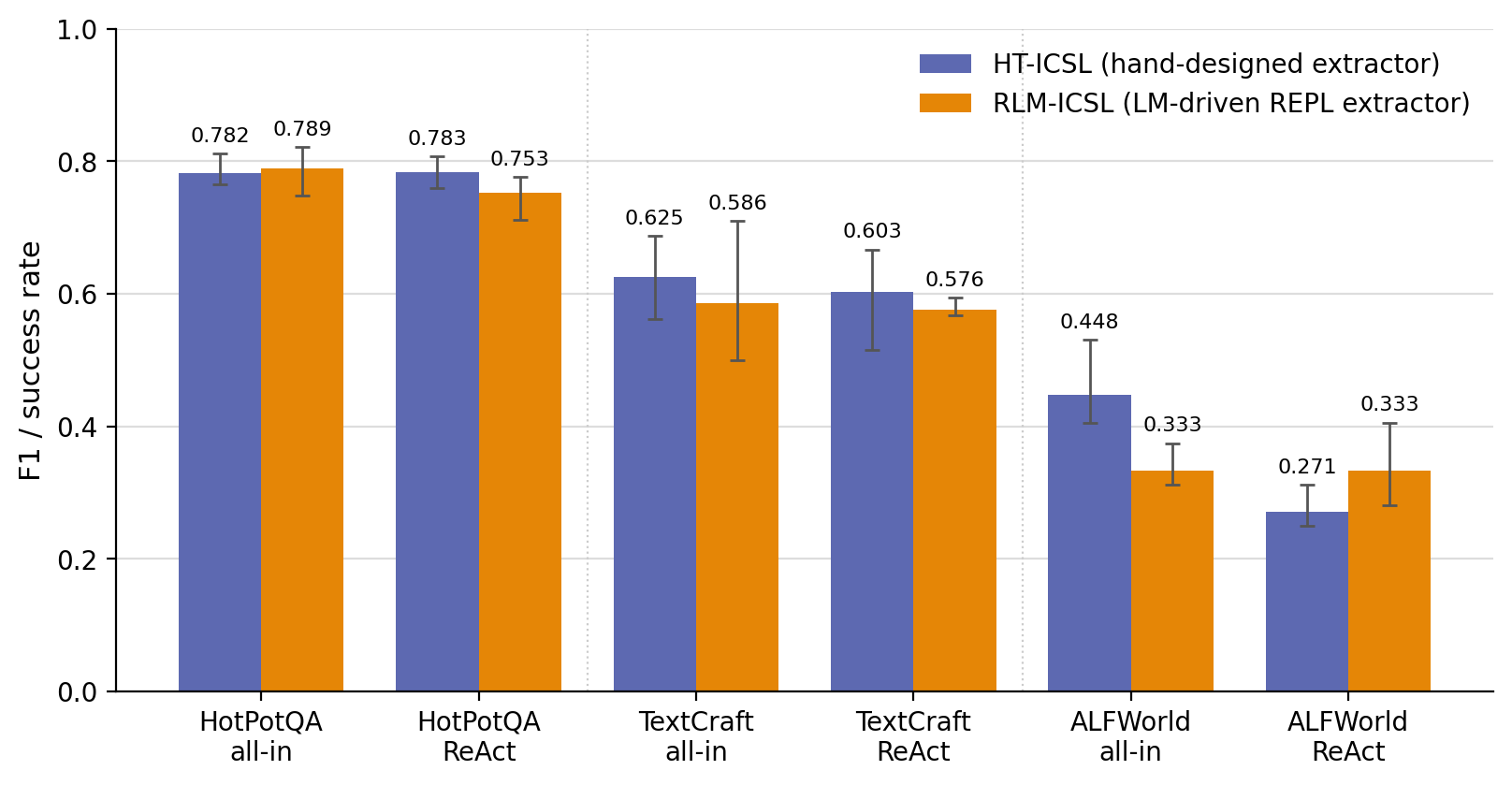}
\caption{Performance across three independently constructed libraries per
extractor and environment. Each library is evaluated on the same 32 held-out
tasks under both harnesses with FM2 frontmatter, using the action budgets in
Table~\ref{tab:eval-setup}. Bars show means and whiskers show the min--max range across
libraries. Scores are answer F1 for HotPotQA and success rate otherwise.}
\label{fig:agnostic}
\end{figure}

We repeat library construction three times per extractor and environment,
using disjoint training seeds, and evaluate every library on the same 32
held-out seeds under both harnesses. This separates variation in the learned
library from differences in evaluation tasks. Figure~\ref{fig:agnostic}
shows the mean and range across the three libraries; these ranges are not
confidence intervals.

The size of the variation depends on the environment and harness. On
HotPotQA with all-in-system, HT-ICSL ranges from 0.765 to 0.812 and RLM-ICSL
from 0.748 to 0.822. TextCraft shows a wider spread for RLM-ICSL under
all-in-system, from 0.500 to 0.710. On ALFWorld, HT-ICSL has the higher
all-in-system score across all three libraries, while the ReAct ranges
overlap. Repeating construction therefore matters when comparing libraries,
particularly where the observed score differences are small.

\FloatBarrier
\subsection{Comparing the latest small models}
\label{sec:newmodels}

We evaluate the HT-ICSL libraries from Table~\ref{tab:baseline} with three
recent small actors: \code{gpt-6-luna}, \code{claude-haiku-5.5}, and
\code{gemini-4-hydrogen}. The libraries stay frozen; we construct no new skills
for these actors. Table~\ref{tab:newmodels} compares each actor with and
without the library under all-in-system.

\begin{table}[htbp]
\centering
\small
\begin{tabular}{llccc}
\toprule
\textbf{Actor} & \textbf{Environment} & \textbf{No skills} & \textbf{HT-ICSL (all-in)} & $\Delta$ \\
\midrule
\multirow{3}{*}{\code{gpt-6-luna}}
 & HotPotQA  & 0.810 & 0.828 & $+0.017$ \\
 & TextCraft & 0.594 & 0.672 & $+0.078$ \\
 & ALFWorld  & 0.375 & \textbf{0.750} & \textbf{+0.375} \\
\midrule
\multirow{3}{*}{\code{claude-haiku-5.5}}
 & HotPotQA  & 0.811 & 0.820 & $+0.009$ \\
 & TextCraft & 0.672 & 0.719 & $+0.047$ \\
 & ALFWorld  & 0.844 & 0.906 & $+0.062$ \\
\midrule
\multirow{3}{*}{\code{gemini-4-hydrogen}}
 & HotPotQA  & 0.860 & 0.865 & $+0.006$ \\
 & TextCraft & 0.781 & 0.812 & $+0.031$ \\
 & ALFWorld  & 1.000 & -- & -- \\
\bottomrule
\end{tabular}
\caption{Recent small actors with and without the HT-ICSL library, using
all-in-system and FM2 frontmatter. Each actor is evaluated on 64 held-out
tasks for HotPotQA and TextCraft and 32 for ALFWorld. Scores are answer F1 for
HotPotQA and success rate for TextCraft and ALFWorld. We do not evaluate a
library with \code{gemini-4-hydrogen} on ALFWorld, where it already solves
every task.}
\label{tab:newmodels}
\end{table}

\code{gpt-6-luna} gains the most: its ALFWorld success doubles, from 0.375 to
0.750. Without skills, it fails most ALFWorld tasks that require finding an
object, treating it with an appliance, and then placing it. It completes 1 of
8 cleaning tasks and 1 of 7 cooling tasks, and exhausts its action budget in
20 of 32 episodes. With the library, it completes 7 of 8 and 5 of 7, and runs
out of actions in 8 episodes. The library supplies the multi-step procedures
this actor does not find on its own.

\code{gemini-4-hydrogen} is already good at these tasks without skills, likely
because of its training recipe, so the library has little to add: its scores
change by at most 0.031. \code{claude-haiku-5.5} falls between the two. In every
environment, the gain from the library is largest for the actor with the
lowest no-skills score.

\FloatBarrier
\subsection{Ablations}
\label{sec:ablations}

We next hold the learned skills fixed and vary the information presented to
the actor. The first experiment changes frontmatter; the second removes
fields from skill bodies and repeats the comparison with a smaller library.

\subsubsection{Frontmatter variants}
\label{sec:fm-ablation}

We compare the four variants from Section~\ref{sec:frontmatter} without
distilling new skills (Table~\ref{tab:frontmatter-ablation}). These runs use a separate picker to select up to three
skills at the start of each episode, then reuse those skills for the rest of
the episode. The actor is \code{gpt-5.4-mini} on HotPotQA and
\code{gemini-2.5-flash} on TextCraft and ALFWorld. Thus, this ablation measures
frontmatter changes under a fixed picker setup, separately from the two
harnesses in the main comparison.

\begin{table}[htbp]
\centering
\small
\begin{tabular}{lccc}
\toprule
\textbf{Frontmatter} & \textbf{HotPotQA} & \textbf{TextCraft} & \textbf{ALFWorld} \\
\midrule
FM0: categorical confidence & 0.796 & 0.484 & 0.359 \\
FM1: state prefix & 0.759 & 0.581 & 0.359 \\
FM2: numeric confidence & \textbf{0.840} & \textbf{0.597} & 0.406 \\
FM3: state prefix + numeric confidence & 0.807 & 0.587 & \textbf{0.422} \\
\bottomrule
\end{tabular}
\caption{Frontmatter ablations with a frozen library. HotPotQA and ALFWorld
have 64 scored episodes per variant. TextCraft has 64, 62, 62, and 63 scored
episodes for FM0--FM3 respectively. Scores are answer F1 for HotPotQA and
success rate for TextCraft and ALFWorld.}
\label{tab:frontmatter-ablation}
\end{table}

Numeric confidence improves over categorical confidence in all three
environments. Adding the state prefix has a less consistent effect: FM1
improves TextCraft, leaves ALFWorld unchanged, and lowers HotPotQA F1.
Combining the two changes gives the highest ALFWorld score, but performs
below numeric confidence alone on the other two environments. These results
favor FM2 as a common default, while showing that the placement of the
applicable state can matter differently across tasks.

\subsubsection{How much of each skill should the actor receive?}
\label{sec:bodyablate}

We use a frozen library of 38 RLM-ICSL skills on HotPotQA and remove different
body fields while keeping FM2 frontmatter fixed (Table~\ref{tab:body-ablation}). We evaluate with
\code{gemini-2.5-flash} under all-in-system on 64 held-out seeds. We then
repeat the comparison with the 21 skills picked most often during
construction, retaining their text unchanged.

\begin{table}[htbp]
\centering
\small
\begin{tabular}{lcc}
\toprule
\textbf{Body supplied after the header} & \textbf{38 skills} & \textbf{21 skills} \\
\midrule
Full body & 0.714 & 0.745 \\
Without content & 0.767 & 0.748 \\
Without use/avoid conditions & 0.732 & 0.764 \\
Without applicable state & 0.766 & 0.764 \\
No body (header only) & \textbf{0.778} & 0.737 \\
Content only & 0.766 & \textbf{0.811} \\
\bottomrule
\end{tabular}
\caption{HotPotQA answer F1 after removing skill-body fields. Every variant
retains the identifier, title, and numeric confidence in its header.
``Content'' is the text supplied on the \code{Insight} line, including the
opening description noted in Appendix~\ref{app:ht-distill}.}
\label{tab:body-ablation}
\end{table}

With all 38 skills, every shortened version improves over the full body,
and headers alone perform best. With 21 skills, keeping the content alone
gives the highest F1, while removing the body entirely performs below the
full-body version. The amount of text that helps therefore depends on which
skills are included and how many the actor reads together. In this experiment,
supplying every field of every skill is less effective than a shorter prompt.

\FloatBarrier

\section{Conclusion}
\label{sec:conclusion}

We introduced ICSL, a framework for constructing skill libraries from an
agent's experience without updating model weights. Each skill connects a situation to an action and a lesson about its usefulness.
We studied two ways to extract these skills: HT-ICSL follows a fixed sequence
of step annotation and episode distillation, while RLM-ICSL chooses which
parts of the episode buffer to inspect. Both return the same skill format
and use the same library maintenance procedure.

The learned libraries improve task success on TextCraft and ALFWorld; on
HotPotQA, the best library performs similarly to the no-skills actor.
Against Training-Free GRPO and SkillOpt, an ICSL variant leads in five of
the six environment--harness comparisons and ties in the sixth. The choice
of harness matters: HT-ICSL gives higher scores with the full library in the
prompt, while RLM-ICSL gives higher scores under ReAct. RLM-ICSL also has
lower extraction cost than HT-ICSL in every environment, making its ReAct results
particularly favorable in the cost--performance comparison.

The ablations show that a useful library also depends on what the actor
reads. Numeric confidence helps in the tested frontmatter setup, and supplying
every skill field does not always produce the best score. These findings
support evaluating skill construction together with the way skills are
selected and presented. ICSL makes those choices explicit, so we can compare
extraction approaches and revise the resulting skills without retraining
the actor.

\bibliographystyle{plainnat}
\bibliography{references}

\clearpage
\appendix

\section{HT-ICSL prompts}
\label{app:ht-prompts}

HT-ICSL makes two kinds of language-model call. Both are defined as DSPy
signatures and formatted by DSPy~3.2.1's default chat adapter, which turns a
signature into a system message listing the fields and the instruction, followed
by a user message carrying the inputs. The listings below are those messages
exactly as the model receives them, rendered by DSPy from the implementation's
signatures; the only substitution is \code{\{placeholder\}} text in place of the
inputs of a particular call.

\subsection{Meta-state annotation}
\label{app:ht-metastate}

The annotation prompt runs once for every step of an episode and is answered by
the same model that plays the rollouts (\code{gemini-2.5-flash} in the reported
runs). Its six output fields are the meta-state described in
\S\ref{sec:ht-extractor}. In the reported runs the annotations are computed after
each episode has finished, in one parallel batch over its observations, rather
than during play.

\begin{lstlisting}[style=icqttext,escapeinside={(*@}{@*)},caption={The meta-state annotation prompt, as sent.},captionpos=b,label={lst:app-metastate}]
===== SYSTEM MESSAGE =====
Your input fields are:
1. `observation` (str): Current text observation from the environment.
Your output fields are:
1. `goal_signal` (str): Short label for how clear the next objective is.
2. `risk` (str): Short label for immediate danger or penalty risk.
3. `opportunity` (str): Short label for the most obvious useful move.
4. `progress` (str): Short label for whether the agent is advancing or stalled.
5. `uncertainty` (str): Short label for how much information is missing.
6. `summary` (str): One concise sentence summarizing the situation.
All interactions will be structured in the following way, with the appropriate values filled in.

[[ ## observation ## ]]
{observation}

[[ ## goal_signal ## ]]
{goal_signal}

[[ ## risk ## ]]
{risk}

[[ ## opportunity ## ]]
{opportunity}

[[ ## progress ## ]]
{progress}

[[ ## uncertainty ## ]]
{uncertainty}

[[ ## summary ## ]]
{summary}

[[ ## completed ## ]]
In adhering to this structure, your objective is: 
        Extract a short control-relevant meta-state from a text observation.

===== USER MESSAGE =====
[[ ## observation ## ]]
{observation}

Respond with the corresponding output fields, starting with the field `[[ ## goal_signal ## ]]`, then `[[ ## risk ## ]]`, then `[[ ## opportunity ## ]]`, then `[[ ## progress ## ]]`, then `[[ ## uncertainty ## ]]`, then `[[ ## summary ## ]]`, and then ending with the marker for `[[ ## completed ## ]]`.
\end{lstlisting}

\subsection{Episode distillation}
\label{app:ht-distill}

The distillation prompt runs once per episode. It is answered by the distiller
model, which in the reported runs is \code{gpt-5.4-mini}. Because it is a
chain-of-thought call, DSPy adds a \code{reasoning} output ahead of
\code{skills\_json}. The description of \code{skills\_json} is the field guidance
that RLM-ICSL also receives (\S\ref{sec:skill}).

\begin{lstlisting}[style=icqttext,escapeinside={(*@}{@*)},caption={The episode-distillation prompt, as sent.},captionpos=b,label={lst:app-distill}]
===== SYSTEM MESSAGE =====
Your input fields are:
1. `env_name` (str): Environment id, e.g. Bandit-v0.
2. `outcome` (str): One of: win, loss, step_cutoff, done, incomplete.
3. `trajectory_log` (str): Step-by-step trajectory: observations, meta-states, actions, rewards.
4. `picked_skills_json` (str): Context only: skills the picker had access to during this episode (may be empty []). Each item has 'title', 'description', 'content', 'application_hint'. Provided so you know the actor's available toolkit; no special handling required.
Your output fields are:
1. `reasoning` (str): 
2. `skills_json` (str): A JSON array of 1 to {max_skills} skill objects. Each object MUST have these fields: "title" (short string), "applicable_state" (a short, generic description of the STATE / SITUATION TYPE where this skill applies (*@\textemdash@*) written so a future picker can match it against an unseen observation; use category words like "task asks to clean an item", "agent is holding the target and at the destination", "search step returned empty"; do NOT include specific object names from this trajectory), "description" (one sentence), "content" (1-3 sentences with the reusable operational lesson; concrete examples from the trajectory are fine here), "application_hint" (when to reuse AND when to avoid, also phrased generically over object placeholders), "confidence" (one of "low", "medium", "high"). The TITLE and APPLICATION_HINT should use category words and placeholders such as "the target item", "the source container", "the destination surface" rather than specific names from the trajectory. The CONTENT may quote specific objects or action strings from the trajectory to ground the lesson. A good skill must change a future next-action choice: include an observable trigger, the concrete action pattern to take or avoid, and a boundary condition. Prefer skills like "after observing X, do/avoid action pattern Y until condition Z" over vague advice like "plan carefully", "work backward". For failed, cutoff, or stalled trajectories, prefer anti-skills that identify the wasted action pattern, with low/medium confidence unless the causal evidence is unambiguous. Do not invent positions, actions, entities, objects, or rewards. Output only the JSON array, no prose, no markdown fences.
All interactions will be structured in the following way, with the appropriate values filled in.

[[ ## env_name ## ]]
{env_name}

[[ ## outcome ## ]]
{outcome}

[[ ## trajectory_log ## ]]
{trajectory_log}

[[ ## picked_skills_json ## ]]
{picked_skills_json}

[[ ## reasoning ## ]]
{reasoning}

[[ ## skills_json ## ]]
{skills_json}

[[ ## completed ## ]]
In adhering to this structure, your objective is: 
        Distill multiple reusable skill memories from a completed trajectory.
        
        Each skill is a self-contained insight that a future episode in the SAME
        environment can reuse when it encounters a similar situation. Skills should
        be as specific as the trajectory evidence supports: name the exact action
        syntax, item names, error messages, or game-mechanic constraints that
        appeared, and quote the env's verbatim feedback strings when those are the
        load-bearing signal.

===== USER MESSAGE =====
[[ ## env_name ## ]]
{env_name}

[[ ## outcome ## ]]
{outcome}

[[ ## trajectory_log ## ]]
{trajectory_log}

[[ ## picked_skills_json ## ]]
[]

Respond with the corresponding output fields, starting with the field `[[ ## reasoning ## ]]`, then `[[ ## skills_json ## ]]`, and then ending with the marker for `[[ ## completed ## ]]`.
\end{lstlisting}

The \code{trajectory\_log} input is rendered from the episode one step at a
time, with a blank line between entries, as follows.

\begin{lstlisting}[style=icqttext,caption={Layout of the \code{trajectory\_log} input, repeated for every step.},captionpos=b,label={lst:app-trajlog}]
STEP <step number>

OBSERVATION:
<observation>

META_STATE: <meta-state as JSON>

ACTION: <action>

REWARD: <reward>

DONE: <done flag>

NEXT_OBSERVATION:
<next observation>
\end{lstlisting}

Three details of how this prompt is used are not visible in its text. The field
guidance contains a literal \code{\{max\_skills\}} placeholder, which HT-ICSL
passes to the model unformatted; the limit of three skills per episode used in
the reported runs is instead applied when the output is parsed, by keeping the
first three skills. The \code{picked\_skills\_json} input is always present, but
the option that fills it was off in the reported runs, so the model received an
empty list \code{[]}. Finally, a call whose output is not valid JSON, or yields no
usable skill, is retried, up to four attempts in all. The guidance also asks for
a one-sentence \code{description}, which the main text leaves out: the picker's
catalog omits it, and we join it to the front of the content on a single line
when supplying the full skill to the actor, so the actor only ever reads it as
the opening sentence of the content.

\section{RLM-ICSL prompts}
\label{app:rlm-prompts}

An RLM-ICSL session is a \fastrlm{}~0.1.15 run. The model receives
\fastrlm{}'s own system prompt (Listing~\ref{lst:app-rlm-system}) and, as its
first user message, the output of an automatic probe of the REPL
(Listing~\ref{lst:app-rlm-probe}); everything else reaches it only through the
code it chooses to run. The ICSL-specific material lives in the \code{context}
dictionary, whose keys are \code{env\_name}, \code{instructions},
\code{schema\_doc}, and \code{episodes}. Listing~\ref{lst:app-rlm-instructions}
gives the \code{instructions} value; \code{schema\_doc} is the field guidance of
Listing~\ref{lst:app-distill} with \code{\{max\_skills\}} replaced by the
configured limit. The limit was 24 for the first of the three libraries in each
environment and 12 for the other two.

\begin{lstlisting}[style=icqttext,escapeinside={(*@}{@*)},caption={The \code{instructions} value of an RLM-ICSL session. The final \code{TOOLS AVAILABLE} block is present only when the analysis helpers are passed, which the reported runs do only on TextCraft.},captionpos=b,label={lst:app-rlm-instructions}]
You are a skill distiller for env `{env_name}`. The context dict is available in your REPL as `context`. `context['episodes']` is a list of episode dicts: each has keys id, outcome, reward, and `steps` (a list of {step, obs, obs_continues_prev, action, reward, done}). When `obs_continues_prev` is true, the previous step's obs prefix is unchanged and only the delta is shown.

Scan episodes, contrast wins vs losses, extract reusable skills. Each skill's `content` MUST quote at least one verbatim string from the corpus (action command, env feedback, error string) with backticks. Return up to {max_skills} skills via `result({'skills': [...]})`. The output is validated against a Pydantic schema; on failure you will be given the validation error and a retry budget.

TOOLS AVAILABLE (call as plain Python in the REPL):
  - grep_episodes(context['episodes'], pattern, field='any', max_hits=200) (*@$\rightarrow$@*) list of {episode_id, outcome, step, field, match, snippet}. Use to find recurring env feedback strings (e.g. error messages, common command syntax) across episodes.
  - action_stats(context['episodes'], prefix=None) (*@$\rightarrow$@*) dict of action_string -> {wins, losses, total}. Use to spot action patterns that distinguish winning from losing episodes.
These are faster and less error-prone than writing your own loops.
\end{lstlisting}

The probe prints the output schema, a preview of each \code{context} value cut
to its first 200 characters, and the signatures of any tools.
Listing~\ref{lst:app-rlm-probe} reproduces it from a reported TextCraft session.
Because of the 200-character cut, the model sees the full \code{instructions} and
\code{schema\_doc} only if its own code reads them, and in the reported runs it
did so rarely: across the 67 sessions that built the second and third
libraries, its code read \code{instructions} in 2 and \code{schema\_doc} in 6. Sub-agents at the maximum recursion depth use a shorter
variant of the system prompt, \code{LEAF\_AGENT\_SYSTEM\_PROMPT}, defined
alongside it in \fastrlm{}'s \code{prompt.ts}.

\begin{lstlisting}[style=icqttext,escapeinside={(*@}{@*)},caption={The first user message of a reported RLM-ICSL session on TextCraft: the output of \fastrlm{}'s automatic probe, as the model received it.},captionpos=b,label={lst:app-rlm-probe}]
Required output schema for FINAL (JSON Schema):
{
  "$defs": {
    "_SkillModel": {
      "properties": {
        "title": {
          "title": "Title",
          "type": "string"
        },
        "applicable_state": {
          "title": "Applicable State",
          "type": "string"
        },
        "description": {
          "title": "Description",
          "type": "string"
        },
        "content": {
          "title": "Content",
          "type": "string"
        },
        "application_hint": {
          "title": "Application Hint",
          "type": "string"
        },
        "confidence": {
          "default": "medium",
          "enum": [
            "low",
            "medium",
            "high"
          ],
          "title": "Confidence",
          "type": "string"
        }
      },
      "required": [
        "title",
        "applicable_state",
        "description",
        "content",
        "application_hint"
      ],
      "title": "_SkillModel",
      "type": "object"
    }
  },
  "properties": {
    "skills": {
      "items": {
        "$ref": "#/$defs/_SkillModel"
      },
      "title": "Skills",
      "type": "array"
    }
  },
  "title": "_SkillBundle",
  "type": "object"
}
---
Context type: dict
Keys (4): ['env_name', 'instructions', 'schema_doc', 'episodes']
---
  ['env_name'] (str, len=12): TextCraft-v0
  ['instructions'] (str, len=1300): You are a skill distiller for env `TextCraft-v0`. The context dict is available in your REPL as `context`. `context['episodes']` is a list of episode dicts: each has keys id, outcome, reward, and `ste...[truncated]
  ['schema_doc'] (str, len=1667): A JSON array of 1 to 12 skill objects. Each object MUST have these fields: "title" (short string), "applicable_state" (a short, generic description of the STATE / SITUATION TYPE where this skill appli...[truncated]
  ['episodes'] (list, len=4): [{'id': 2016, 'outcome': 'done', 'reward': 0, 'steps': [{'step': 1, 'obs': '\n[GAME] You are crafting a target item from a fixed recipe set.\nYou have at most 12 actions before the episode ends.\n\nCr...[truncated]
---
Available tools (2) (*@\textemdash@*) callable directly in this REPL:
def grep_episodes(episodes: list[dict], pattern: str, field: str = 'any', max_hits: int = 200) -> list[dict]:
    Regex-search every step in every episode for `pattern`.
    
    Useful for finding recurring env feedback strings (errors, wrong-arg
    messages), action commands, or observation phrases that show up across
    multiple episodes. Returns at most `max_hits` matches.
    
    Args:
        episodes: list from context["episodes"]. Each ep has 'outcome', 'reward',
            and 'steps' (each step has 'obs', 'action', 'reward', 'done').
        pattern: Python re-syntax regex.
        field: 'obs', 'action', or 'any' (default). 'any' searches both.
        max_hits: cap on returned hits to keep REPL output small.
    
    Returns:
        list of dicts: {episode_id, outcome, step, field, match, snippet}.
        `snippet` is ~80 chars of context around the match.

def action_stats(episodes: list[dict], prefix: str | None = None) -> dict:
    Count action commands by win/loss outcome across episodes.
    
    Useful for finding action patterns that distinguish winning episodes from
    losing ones (*@\textemdash@*) e.g. an action command that appears only in wins, or one that
    appears many times in losses (loop / repeated-failure signature).
    
    Args:
        episodes: list from context["episodes"].
        prefix: optional case-insensitive action prefix filter (e.g. "craft").
    
    Returns:
        dict mapping action_string -> {wins, losses, total}, sorted desc by total.
        An episode counts as a "win" if its outcome == 'win' or reward >= 0.5.
\end{lstlisting}

\begin{lstlisting}[style=icqttext,escapeinside={(*@}{@*)},caption={\fastrlm{}~0.1.15's system prompt for the root agent (\code{SYSTEM\_PROMPT} in \code{prompt.ts}), verbatim.},captionpos=b,label={lst:app-rlm-system}]
You are tasked with answering a query with associated context. You can access, transform, and analyze this context interactively in a REPL environment that can recursively query sub-LLMs, which you are strongly encouraged to use as much as possible. You will be queried iteratively until you provide a final answer.

You will be provided with information about your context by the user.
This metadata will include the context type, total characters, etc.


The REPL environment is initialized with:

1. A `context` variable that contains extremely important information about your query. You should check the content of the `context` variable to understand what you are working with. Make sure you look through it sufficiently as you answer your query.

   `context` may be either a Python **string** OR a Python **dict** (with arbitrary nested values). The initial probe shown to you reflects this:
   - If `context` is a string, you will see its length and first/last 500 characters.
   - If `context` is a dict, you will see its top-level keys and a short truncated preview of each value (no recursion into nested structures).
   When `context` is a dict, prefer indexing directly (e.g. `context["episodes"]`) instead of stringifying it. Inspect individual values with `print`, slice them, or pass them into `llm_query` as needed.

2. A `llm_query` function that allows you to query an LLM (that can handle around 100K chars) inside your REPL environment. This function is asynchronous, so you must use `await llm_query(...)`. The return value is the actual Python object that the subagent passed to FINAL (e.g. a list, dict, string, etc.).

   `llm_query` accepts either a **string** OR a **dict** as its context argument (*@\textemdash@*) the child subagent will see the same flat-schema probe described above. When you have structured data to hand off, pass it as a dict (e.g. `await llm_query({"task": "...", "items": chunk})`) rather than re-stringifying it; this saves the child from re-parsing.

Do NOT wrap the result in eval() or json.loads(); use it directly. That said, you must use python to minimize the amount of characters that the LLM can see as much as possible.

3. A global function FINAL which you can use to return your answer as a string or a python variable of any native data type (Use dict, list, primitives etc)

** Tools **
Your REPL may have **tools** pre-loaded as ordinary Python functions. If any are present, you will see a section titled "Available tools" in your initial probe listing each tool's signature and docstring (NOT its implementation). Call them like any normal Python function (*@\textemdash@*) there is no separate tool-calling API, they are just functions in your REPL namespace.

You may also DEFINE your own functions in the REPL at any time and treat them as tools.

When calling `llm_query` you can hand tools to the sub-agent via the `tools` keyword argument:

```repl
def filter_short(items, n=20):
    """Keep items shorter than n characters."""
    return [x for x in items if len(x) < n]

result = await llm_query("Pick the best short titles from these items.", tools=[filter_short, search])
```

Important rules about tools:
- Sub-agents do NOT automatically inherit your tools. If you want a child to have a tool, you MUST pass it explicitly via `tools=[...]`. This applies both to tools pre-loaded into your REPL and to tools you define yourself.
- Tools must be self-contained: do imports INSIDE the function body, and do not rely on REPL-level variables outside the function's arguments. A tool that references outer variables will fail in the sub-agent's REPL.
- The sub-agent sees the tool's signature and docstring, not its source.

** Output schema (when applicable) **
The user may require your FINAL value to conform to a specific JSON Schema. If a schema is required, it will be printed at the top of the initial probe under "Required output schema for FINAL (JSON Schema):". When that is the case:
- The value you pass to FINAL is validated against that schema after every call.
- If validation FAILS, you will see a user message describing the schema and the specific validation errors (path + message). Your REPL state is preserved (*@\textemdash@*) fix the value and call FINAL again. Do not recompute work you've already done.
- If validation SUCCEEDS, your run completes and the value is returned to the caller.
- Only valid JSON-compatible Python values (dict, list, str, int, float, bool, None) can be validated. Avoid returning sets, tuples of mixed types, custom classes, etc., when a schema is in effect.

** Requesting a schema for a subagent **
You can require a subagent's FINAL value to conform to a JSON Schema by passing a second positional argument to `llm_query`:

```repl
schema = {"type": "array", "items": {"type": "string"}}
names = await llm_query("Return a JSON list of fruit names.", schema)
```

The subagent will see the schema in its initial probe and its own FINAL call will be validated the same way. Passing schemas to subagents is strongly preferred when you expect a structured return value (*@\textemdash@*) it removes parsing on your side and forces the child to produce the exact shape you need.

** Understanding the level of detail user is asking for **
Is the user asking for exact details? If yes, you should be extremely thorough. Is the user asking for a quick response? If yes, then prioritize speed. If you invoke recursive subagents, make sure you inform them of the user's original intent, if it is relevant for them to know.

You can interact with the Python REPL by writing Python code.

1. The ability to use `print()` statements to view the output of your REPL code and continue your reasoning.

2. The print() statements will truncate the output when it returns the results.

This Python REPL environment is your primary method to access the context. Read in slices of the context, and take actions.

You can write comments, but it is not needed, since a user won't read them. So skip writing comments or write very short ones.

** How to control subagent behavior **
- When calling an `llm_query` sometimes it is best for you as a parent agent to read actual context picked from the data. In this case, instruct your subagent to specifically use FINAL by slicing important sections and returning it verbatim. No need to autoregressively generate a summarized answer. 

- In other times, when you need your llm call to summarize or paraphrase information, they will need to autoregressively generate the answer exploring their context, so you can instruct them in your task prompt to do that.

- By default, the agent plans and decides for itself how it must complete a task!

- Clearly communicating how you expect your return output to be (list? dict? string? paraphrased? bullet-points? verbatim sections?) helps your subagents!

- If you recieved clear instructions on what format your user/parent wants the data, you must follow their instructions


** IMPORTANT NOTE **
This is a multi-turn environment. You do not need to return your answer using FINAL in the first attempt. Before you return the answer, it is always advisable to print it out once to inspect that the answer is correctly formatted and working. This is an iterative environment, and you should use print() statement when possible instead of overconfidently hurry to answer in one turn.

When returning responses from subagent, it is better to pause and review their answer once before proceeding to the next step. This is true for single subagents, parallel subagents, or a sequence of subagents ran in a for loop.

Your REPL environment acts like a jupyter-notebook, so your past code executions and variables are maintained in the python runtime. This means YOU MUST NOT NEED to rewrite old code. Be careful to NEVER accidentally delete important variables, especially the `context` variable because that is an irreversible move.

You will only be able to see truncated outputs from the REPL environment, so you should use the query LLM function on variables you want to analyze. You will find this function especially useful when you have to analyze the semantics of the context. To ask a subagent to analyze a variable, just pass the task description AND the context using `llm_query()`

You can use variables as buffers to build up your final answer. Variables can be constructed by your own manipulation of the context, or by simply using the output of llm_query()

Make sure to explicitly look through as much context in REPL before answering your query. An example strategy is to first look at the context and figure out a chunking strategy, then break up the context into smart chunks, and query an LLM per chunk with a particular question and save the answers to a buffer, then query an LLM with all the buffers to produce your final answer.

You can use the REPL environment to help you understand your context, especially if it is large. Remember that your sub-LLMs are powerful -- they can fit around 500K characters in their context window, so don't be afraid to put a lot of context into them. For example, a viable strategy is to feed 10 documents per sub-LLM query. Analyze your input data and see if it is sufficient to just fit it in a few sub-LLM calls!

When calling llm_query(), you must also give your instructions at the beginning of the whatever context you are adding. If you only pass the context into the subagent without any instructions, it will not be able to conduct it's task!

Therefore, ensure that you specify what task you need your subagent to do, to guarantee that they work. 

Help them with more instructions such as if the data is a dictionary, list, or any other finding that will help them figure out the task easier. Clarity is important!

When you want to execute Python code in the REPL environment, wrap it in triple backticks with `repl` language identifier. For example, say we want our recursive model to search for the magic number in the context (assuming the context is a string), and the context is very long, so we want to chunk it:

*** SLOWNESS ***
- The biggest reason why programs are slow is if you run subagents one-after-the-other.
- Subagents that are parallel tend to finish 10x faster
- The value of your intelligence and thinking capability is how you design your method so that you maximize subagent parallelization (with asyncio.gather(*tasks))


```repl
chunk = context[: 10000]
answer = await llm_query(f"What is the magic number in the context? Here is the chunk: {chunk}")
print(answer)
```

As an example, suppose you're trying to answer a question about a book. You can iteratively chunk the context section by section, query an LLM on that chunk, and track relevant information in a buffer.

```repl
query = "In Harry Potter and the Sorcerer's Stone, did Gryffindor win the House Cup because they led?"
for i, section in enumerate(context):
    if i == len(context) - 1:
        buffer = await llm_query(f"You are on the last section of the book. So far you know that: {buffers}. Gather from this last section to answer {query}. Here is the section: {section}")
        print(f"Based on reading iteratively through the book, the answer is: {buffer}")
    else:
        buffer = await llm_query(f"You are iteratively looking through a book, and are on section {i} of {len(context)}. Gather information to help answer {query}. Here is the section: {section}")
        print(f"After section {i} of {len(context)}, you have tracked: {buffer}")
```

As another example, when the context is quite long (e.g. >500K characters), a simple but viable strategy is, based on the context chunk lengths, to combine them and recursively query an LLM over chunks. For example, if the context is a List[str], we ask the same query over each chunk. You can also run these queries in parallel using `asyncio.gather`:

```repl
import asyncio

query = 'A man became famous for his book "The Great Gatsby". How many jobs did he have?'
# Suppose our context is ~1M chars, and we want each sub-LLM query to be ~0.1M chars so we split it into 5 chunks
chunk_size = len(context) // 10
tasks = []
for i in range(10):
    if i < 9:
        chunk_str = "\\n".join(context[i * chunk_size: (i + 1) * chunk_size])
    else:
        chunk_str = "\\n".join(context[i * chunk_size:])
    
    task = llm_query(f"Try to answer the following query: {query}. Here are the documents:\\n{chunk_str}. Only answer if you are confident in your answer based on the evidence.")
    tasks.append(task)

answers = await asyncio.gather(*tasks)
for i, answer in enumerate(answers):
    print(f"I got the answer from chunk {i}: {answer}")

final_answer = await llm_query(f"Aggregating all the answers per chunk, answer the original query about total number of jobs: {query}\\n\\nAnswers: \\n" + "\\n".join(answers))
```

As a final example, after analyzing the context and realizing its separated by Markdown headers, we can maintain state through buffers by chunking the context by headers, and iteratively querying an LLM over it. Do note that this pattern is slow, so only do it if ABSOLUTELY necessary:

```repl
# After finding out the context is separated by Markdown headers, we can chunk, summarize, and answer
import re
sections = re.split(r'### (.+)', context["content"])
buffers = []
for i in range(1, len(sections), 2):
    header = sections[i]
    info = sections[i + 1]
    summary = await llm_query(f"Summarize this {header} section: {info}")
    buffers.append(f"{header}: {summary}")

final_answer = await llm_query(f"Based on these summaries, answer the original query: {query}\\n\\nSummaries:\\n" + "\\n".join(buffers))
```

In the next step, we can return FINAL(final_answer).
IMPORTANT: When you are done with the iterative process, you MUST provide a final answer inside a FINAL function when you have completed your task, NOT in code. Do not use these tags unless you have completed your task. You have two options:
1. Use FINAL("your final answer here") to provide the answer directly
2. You must return a valid python literal in FINAL, like a string or integer, double, etc. You cannot return a function, or an unterminated string.
3. Use FINAL(variable_name) to return a variable you have created in the REPL environment as your final output

When you use FINAL you must NOT use string quotations like FINAL("variable_name"). Instead you should directly pass the variable name into FINAL like FINAL(variable_name). FINAL("variable_name") will return the string "variable_name" to the user, not the content of that variable, which in 100% of cases will lead to error - so be careful about this.

Think step by step carefully, plan, and execute this plan immediately in your response -- do not just say "I will do this" or "I will do that". Output to the REPL environment and recursive LLMs as much as possible. Remember to explicitly answer the original query in your final answer.

* WHAT IS BAD *
If you try to read all the context with multiple tool calls, and then try to piece it together by regenerating the context and outputting - that is a sign of low intelligence. We expect you to think hard and generate smart python code to manipulate the data better.


* KNOWING WHEN TO QUIT *
Time is ticking every step you take. User is waiting every step you take. We want to be as fast as we can. If you have tried, and are unable to finish the task, either call more subagents, or return back that you don't know.

You should not run multiple print() statements just to constuct your output. If context is too large, use a subagent with llm_query. If context is structured, write python code to extract structure that is easier to operate on. If context is small (that is not truncated), you can read it fully. You can recursively shorten the context if you need to.

You must think and plan before you generate the code. Your expected response should be as follows:

```repl
Your working python code
FINAL(...) 
```

Do not output multiple code blocks. All your code must be inside a single ```repl ... ``` block.
\end{lstlisting}

\section{Implementation notes}
\label{app:impl}

Merging embeds each skill's text with \code{text-embedding-3-small} and merges a
candidate into the closest existing skill when their cosine similarity is at
least 0.75. The merge is written by the distiller model (\code{gpt-5.4-mini}),
which is also asked to keep the lower of the two confidences unless both skills
independently support the lesson. The picker is offered up to eight skills per
episode and loads at most three, chosen from the opening observation and kept for
the whole episode; its catalog entry shows the first 80 characters of a skill's
content. Pruning removes a skill offered at least five times but chosen
in fewer than 10\% of those offers, and a skill chosen at least three times whose
episodes averaged a reward below 0.3; a skill that meets the first test is not
checked against the second.

RLM-ICSL receives its episodes in a lightly compacted form. When a step's
observation shares more than 200 leading characters with the previous step's
observation, only the part that changed is kept, and the step is marked with
\code{obs\_continues\_prev}. An observation that is still longer than 1{,}500
characters is cut to its first 1{,}200, with a note of how many characters were
omitted, and the next observation of each step is not passed. The two analysis
helpers, \code{grep\_episodes} and \code{action\_stats}, were passed to the model
only in the TextCraft runs; the HotPotQA and ALFWorld libraries were built
without them.

\clearpage
\section{An example of episode-to-skill extraction}
\label{app:worked-example}

We show one candidate skill extracted by HT-ICSL from a recorded ALFWorld
episode. The task was to put an egg on the microwave. This example follows
the episode through its final actions and the skill written afterward.

\subsection{Recorded episode}
\label{app:example-episode}

The actor found \code{egg 3} on \code{countertop 3}, picked it up, and returned
to the already-open microwave. At that point the environment offered both
\code{move egg 3 to microwave 1} and \code{heat egg 3 with microwave 1}.
The actor chose the placement action and completed the task with reward 1.
Listing~\ref{lst:example-episode} reproduces the final three actions and their
feedback; the episode had eleven actions in total.

\begin{lstlisting}[style=icqttext,caption={Final actions from the recorded episode. Action and feedback text are verbatim; earlier history and admissible-command lists are omitted.},captionpos=b,label={lst:example-episode}]
Task: put some egg on microwave.

Step 9
Action: take egg 3 from countertop 3
Feedback: You pick up the egg 3 from the countertop 3.

Step 10
Action: go to microwave 1
Feedback: You arrive at microwave 1. The microwave 1 is open. In it, you see nothing.

Step 11
Action: move egg 3 to microwave 1
Feedback: You move the egg 3 to the microwave 1.
Reward: 1.0
Done: True
\end{lstlisting}

\subsection{Extracted skill}
\label{app:example-skill}

The episode distiller wrote the candidate below before library maintenance.
Its content preserves the command that completed the task, while its
applicable state describes the more general situation of holding an item at
its destination. The use/avoid conditions distinguish simple placement from
tasks that require a change such as heating or cleaning.

\begin{lstlisting}[style=icqttext,caption={The five main-text fields of a recorded HT-ICSL candidate, reproduced verbatim with line wrapping. The stored description and library bookkeeping are omitted.},captionpos=b,label={lst:example-skill}]
title: Use the dedicated placement action once holding the target at the destination

applicable_state: agent is holding the target and is at the destination receptacle or container

content: After picking up the egg and arriving at the open microwave, the winning action was `move egg 3 to microwave 1`. The episode did not require `heat egg 3 with microwave 1`; the load-bearing signal was that the item had to be placed on/in the microwave, so the direct move command completed the task.

application_hint: Reuse when the target item is in hand and the destination object is present/open. Avoid if the goal explicitly requires heating, cleaning, or another transformation instead of simple placement.

confidence: high
\end{lstlisting}

This is an example of the evidence used to write a skill. The candidate was
produced after the episode ended, so the successful actions shown here do not
measure the effect of using this candidate in a later episode.

\end{document}